%% file: main.tex
\documentclass{article}

\ifdefined\pdfsuppressptexinfo
\fi

\usepackage{iclr2027_conference,times}
\input{math_commands.tex}

\usepackage{algorithm}
\usepackage[noend]{algpseudocode}
\usepackage{amsmath}
\usepackage{amssymb}
\usepackage{booktabs}
\usepackage{float}
\usepackage{graphicx}
\usepackage{mdframed}
\usepackage{microtype}
\usepackage{multirow}
\usepackage[table]{xcolor}
\usepackage{xspace}
\usepackage{hyperref}
\usepackage{url}
\usepackage{wrapfig}

\hypersetup{
  colorlinks=true,
  linkcolor=black,
  citecolor=black,
  urlcolor=blue
}

\newcommand{\method}{\textsc{AoG}\xspace}
\newcommand{\policyone}{Policy~1\xspace}
\newcommand{\policytwo}{Policy~2\xspace}

\newmdenv[
  backgroundcolor=gray!8,
  linecolor=gray!45,
  linewidth=0.5pt,
  roundcorner=0pt,
  innerleftmargin=6pt,
  innerrightmargin=6pt,
  innertopmargin=4pt,
  innerbottommargin=4pt,
  skipabove=6pt,
  skipbelow=6pt,
  frametitlebackgroundcolor=gray!55,
  frametitlefont=\color{white}\bfseries\small,
  frametitleaboveskip=4pt,
  frametitlebelowskip=4pt
]{schemaframe}

\title{\method: Uncertainty-Guided Adaptive Reasoning over Knowledge Graphs}

\iclrfinalcopy
\author{%
Jiujiu Chen$^{1}$,
Yazheng Liu$^{1}$,
Sihong Xie$^{1}$,
Hui Xiong$^{1,2}$ \\
$^{1}$The Hong Kong University of Science and Technology (Guangzhou) \\
$^{2}$The Hong Kong University of Science and Technology
}

\begin{document}

\maketitle
\lhead{Preprint} 

\begin{abstract}
The strong reasoning capabilities of large language models (LLMs) enable  
LLM-based agents to solve complex reasoning tasks through interactions 
with external tools and knowledge base. These interactions incur token 
and latency costs, but their benefits vary across decisions.
In knowledge graph reasoning under a limited action budget, 
uniform exploration effort can waste actions on clear relation
choices while leaving ambiguous ones insufficiently inspected.
Reusing execution feedback poses another challenge: agents must avoid 
repeating verified failures without excluding actions that may be 
valid in a changed context.
To address these challenges, we introduce \method, a training-free
reasoning agent over knowledge graphs that couples on-demand
evidence acquisition with retry-scoped exact traversal exclusions. 
It uses uncertainty to switch relation exploration policy 
and bounded graph inspection.
Verified local failures are retained in the current retry state as exact
traversal exclusions. The key is scoped to the current query and chain
fingerprint and does not encode all semantic context fields.
Evaluation across three KGQA benchmarks shows that 
\method achieves a favorable balance of answer quality and inference 
cost when compared with training-free agents under the reported inference settings.
\end{abstract}

\input{sections/introduction}
\input{sections/related_work}
\input{sections/method}

\input{sections/experiments}

\section{Conclusion}

We presented \method, a training-free KGQA agent that couples
uncertainty-guided structural inspection with retry-scoped exact
traversal exclusions. Tool-validated failures constrain subsequent actions
on the same retry checkpoint. Experiments
on CWQ, WebQSP, and GrailQA with two frozen LLM backbones show a
favorable balance between answer quality and inference cost relative
to training-free agents under the reported inference settings. Ablations
support uncertainty-guided exploration and retry-scoped exact exclusions,
with dataset-dependent effects
on tokens and latency. These findings highlight the value of adaptive
evidence acquisition and explicit retry exclusions over
repeating an already failed traversal.

\subsection*{AI use statement}
In this work, we used generative AI tools for language editing 
and to assist with code debugging. Besides, we used gpt-5.6-luna 
and deepseek-v4-flash as the LLM-based agent backbones in the 
experiments. The authors remain responsible for the implementation, 
reported results, and manuscript.

\subsection*{Reproducibility statement}
Section~\ref{sec:experiments} specifies the research questions, dataset splits, 
two LLMs are implemented by APIs, quality and efficiency metrics. 
Appendices~\ref{app:datasets} and \ref{app:gold-edge-evaluation} detail dataset 
coverage and edge scoring.
Section~\ref{sec:hyperparameters} provides the main defaults and
one-factor grids, and Appendix~\ref{app:reproduction} provides additional
router settings. The protocol in Section~\ref{sec:evaluation-protocol} requires
frozen prompts, configuration, KG snapshot, and question IDs, with gold
answers and relation paths reserved for offline evaluation. 

\bibliography{references}
\bibliographystyle{iclr2027_conference}

\appendix
\newpage
\input{sections/appendix}

\end{document}

%% file: math_commands.tex
\usepackage{amsmath,amsfonts,bm}

\def\eqref#1{equation~\ref{#1}}

\def\1{\bm{1}}

\DeclareMathAlphabet{\mathsfit}{\encodingdefault}{\sfdefault}{m}{sl}
\SetMathAlphabet{\mathsfit}{bold}{\encodingdefault}{\sfdefault}{bx}{n}



%% file: sections/introduction.tex
\section{Introduction}
\label{sec:introduction}

Large language models (LLMs) have already demonstrated strong performance
in natural language question reasoning \citep{brown2020language,
huang2023towards,qiao2023reasoning}.
Recently, LLM-based agents extend these capabilities to complex, multi-step
tasks by interleaving reasoning with tool use and interactions
with external environments \citep{yao2023react,zhou2024language}.
Efficient agents require balancing task progress, exploration,
and failure recovery under limited resource budgets
\citep{liu2026budgetaware,liu2026budgetconstrained}.
Recent work improves efficiency through adaptive workflow
scheduling \citep{xiang2026llmasscheduler} and experience-driven
model routing \citep{zhang2026evoroute}.
A key trade-off is acquiring sufficient verification evidence
while preserving resources for task completion.
We study this trade-off in knowledge graph question answering
(KGQA) \citep{pan2024unifying,yang2024give,zhou2024cogmg},
focusing on training-free agents that explore graphs without
updating model parameters
\citep{jiang2023structgpt,chen2024pog,huang2024queryagent,
sun2026sog,zhao2026vog}.
In this setting, resolving ambiguous relation choices may require
additional verification, which consumes action budgets also needed
for task completion.
Moreover, a verified failure in one execution context does
not necessarily justify excluding the same action in another.
This raises a central question:
\emph{Under a limited action budget, how can an LLM-based agent
acquire verification evidence on demand and turn verified local
failures into safely reusable action constraints on KG-based reasoning?}

\begin{figure}[t]
    \centering
    \includegraphics[width=0.98\linewidth]{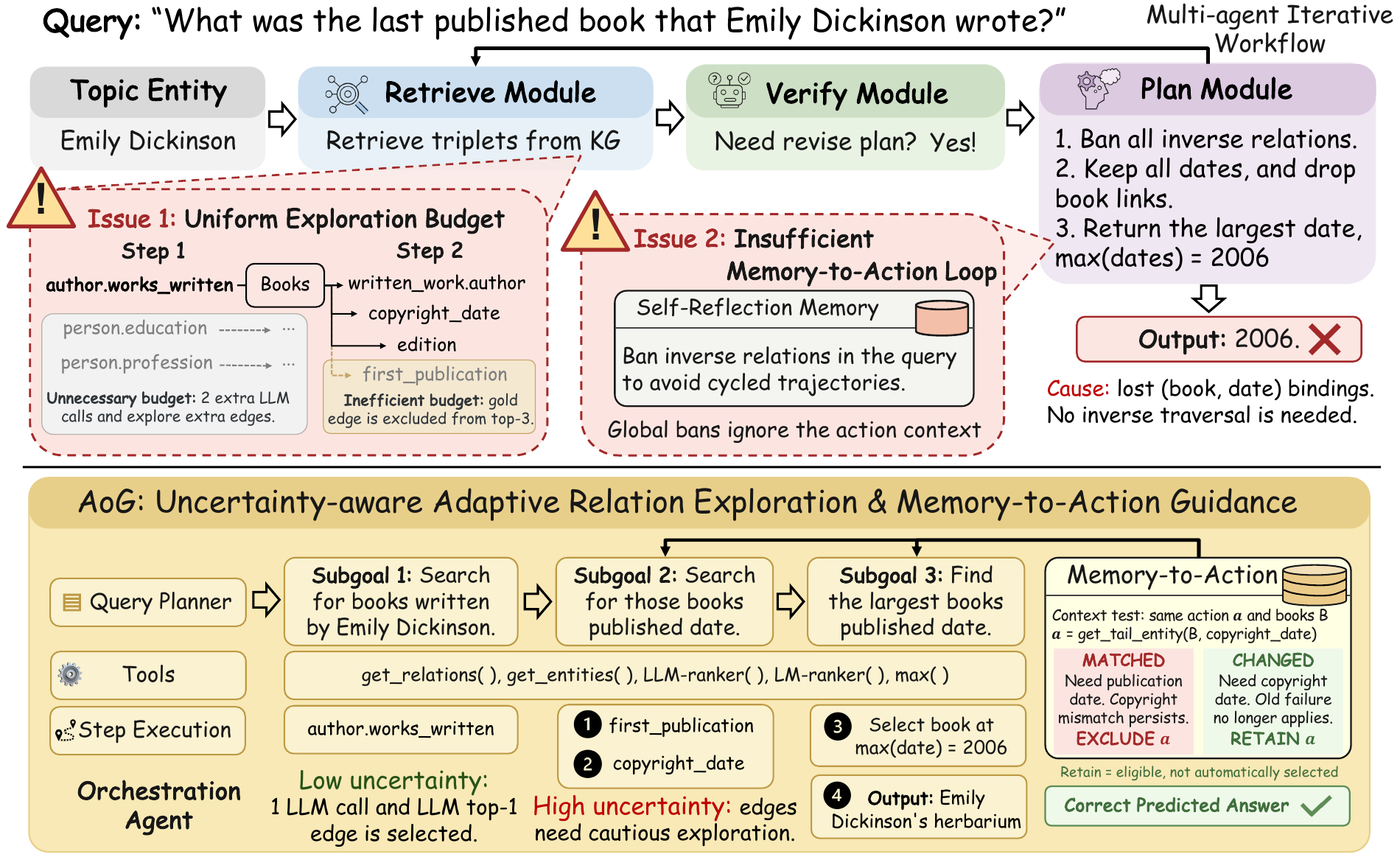}
    \caption{Illustration of the difference in the existing 
    methods and our proposed \method. Two issues in budget-limited 
    agentic reasoning. Issue 1 is uniform exploration budget 
    allocation overlooking differences across relation decisions.
    Issue 2 shows that an incomplete memory-to-action loop can 
    lead to inappropriate exclusion of valid actions when the 
    reasoning context changes.}
    \label{fig:motivation}
\end{figure}

The first issue is determining how to allocate the exploration
budget adaptively across decisions rather than uniformly.
In graph reasoning, relation decisions exhibit different levels of 
uncertainty. For relatively clear choices, fast execution followed 
by outcome validation can avoid unnecessary inspection of alternatives.
For ambiguous choices, semantic relevance alone may not be sufficient to 
distinguish candidates whose reachable entities, property values, or 
subsequent connections differ in their ability to satisfy the current subgoal.
Additional structural inspection can reveal these differences,
but incurs costs that must be balanced against the remaining execution
needs.
Applying the same exploration budget to every decision can 
waste resources on clear choices while leaving important ambiguities
unresolved, as illustrated by Issue~1 in Figure~\ref{fig:motivation}.
The key challenge is to decide when further inspection is warranted, 
rather than uniformly allocate the budget on the relation searching. 

The second issue is closing the memory-to-action loop by
turning verified local failures into safely reusable action
constraints.
Existing methods support self-correction through environmental
feedback~\citep{huang2024queryagent}, reflection-guided
backtracking~\citep{chen2024pog}, or evidence-based plan
revision~\citep{zhao2026vog}.
However, reflection and plan revision alone do not specify
how verified failure evidence should constrain subsequent
actions or when those constraints remain applicable.
Ignoring an applicable failure can waste the action budget
on repeated unproductive exploration, whereas reusing its
exclusion after the inputs or requirements change may block
a valid action, as illustrated by Issue~2 in
Figure~\ref{fig:motivation}.
The key challenge is to leverage verified local failures
and to reuse the resulting action constraints only when 
the supporting evidence remains applicable to the candidate 
action and its context.

To address these connected challenges, we propose \method,
a single training-free adaptive reasoning agent over knowledge graphs
that couples on-demand evidence acquisition with retry-scoped exact
traversal exclusions.
Firstly, \method leverage two rankers' views to measure the relation 
uncertainty, which provides a gate to switch the relation decision policy. 
\policyone handles low-uncertainty states through quick expansions on 
certain relation. High uncertainty or an unsuccessful quick execution 
triggers \policytwo, which performs cautious exploration and selects 
candidates using reciprocal rank fusion (RRF) \citep{cormack2009rrf}.
The switch mechanism adaptively allocates additional graph exploration 
to uncertain relation decisions. Secondly, \method retains verified 
failures as exact traversal exclusions in the current retry checkpoint. These
records are retained only for the same query and chain fingerprint. The key
uses the step, source entities, direction, and relation, so it does not encode
all semantic context fields. 
We evaluate \method on three real-world KGQA datasets, and demonstrate
a favorable trade-off between answer quality and reasoning efficiency against 
training-free baselines under the reported inference settings.

%% file: sections/related_work.tex
\section{Related Work}
\label{sec:related}

\textbf{Learning-Based KG-Enhanced Reasoning.}
Learning-based KGQA methods construct executable query statements or 
learn policies for graph reasoning.
Earlier approaches include constraint-aware query graph construction
in QGG~\citep{lan2020query}, logical-form ranking and generation in
RNG-KBQA~\citep{ye2022rngkbqa}, and reuse of stored (question, SPARQL)
pairs in CBR-KBQA~\citep{das2021case}.
With the advent of LLMs, learning-based paradigms have expanded toward 
relation planning~\citep{luo2024reasoning}, sub-goal decomposition~\citep{fang2024dara}, 
tool use~\citep{jiang2025kgagent}, and learned graph retrieval for 
evidence provision~\citep{mavromatis2025gnnrag}.
Recent work also optimizes dynamic exploration and recovery.
EoG~\citep{yan2026exploreongraph} and ISP-KGR~\citep{song2026interactive}
employ reinforcement learning for graph exploration and executable
clause generation, respectively.
CLAUSE~\citep{zhao2026clause} learns budget-constrained policies for
graph exploration and evidence selection.
GraphWalker~\citep{xu2026graphwalker} learns reflection and recovery
through fine-tuning on expert trajectories.
Despite their success, these approaches require task-specific supervision, 
hand-crafted reasoning trajectories, or learned auxiliary modules.
In contrast, \method requires no task-specific training and performs 
adaptive reasoning at inference time.

\textbf{LLM-based Training-free Agentic Methods.}
A parallel line of research grounds LLM reasoning in KGs strictly during 
inference without training. Early attempts focus on prompting methods, 
retrieving relevant facts~\citep{baek2023knowledgeaugmented}
or constraining generated query drafts~\citep{li2023fewshot}.
Subsequent agentic approaches introduce iterative decision-making to control 
exploration, such as pruning traversal candidatesin in ToG~\citep{sun2024think}, 
abstracting relation spaces with super-relations~\citep{wang2025reasoning}, 
or grounding navigation in available relations and reasoning history~\citep{sun2026sog}.
Besides, execution feedback is increasingly integrated for reflection and recovery.
For instance, PoG~\citep{chen2024pog} maintains explored subgraphs and reasoning paths 
for backtracking.
QueryAgent~\citep{huang2024queryagent} leverages intermediate variables and 
execution results for error diagnosis.
ODA~\citep{sun2024oda} combines KG observations with action outcomes
to guide reflection and subsequent interactions.
DoG~\citep{ma2025dog} updates sub-questions and topic entities iteratively 
via multi-agent debate.
VoG~\citep{zhao2026vog} combines entropy-based candidate sampling
with feedback-guided plan revision.
These methods improve graph reasoning through adaptive retrieval
and feedback-guided revision.
However, adjusting retrieval breadth does not specify
when a relation decision needs further exploration.
Likewise, revising a plan using feedback does not establish when
a previous failure justifies excluding an action.
Without explicit criteria, exploration may be repeated unnecessarily,
and failure evidence may be ignored or applied too broadly.
Our work addresses these gaps to improve inference
efficiency and reduce inappropriate action exclusions.

%% file: sections/method.tex
\section{Preliminary}

\textbf{Knowledge Graph (KG).} 
A knowledge graph $\mathcal{G}=(\mathcal{E},\mathcal{R})$ is a 
large set of triplets $\{<h,r,t>| h,t \in \mathcal{E}, r \in \mathcal{R}\}$, 
where $\mathcal{E}$ is the entity set and $\mathcal{R}$ denotes relation set. 

\textbf{Tools.} The agent operates on entities, relations, and 
intermediate variables through four types of tools. KG tools are 
used to fetch query-related entities and relations. Rankers 
score relations for the given query. Constraint tools are leveraged 
for counting, comparisons and extrema operations. The End tool publishes
the grounded answer locally without consuming an action.

\textbf{Problem Statement.} Given a natural-language query $q$ and a KG $\mathcal{G}$,
the goal of knowledge graph question answering (KGQA) is to seek an answer 
supported by the KG trajectory starting from the a topic entity in $q$. 
The answer should be entities, or an aggregation of entities, 
such as a numerical count. We leverage a training-free agent to perform 
stepwise KG-based reasoning under a given action budget $T_{\max}$, optimizing the 
high reasoning accuracy with low cost and latency.
Let $\mathcal{A}$ denote the agent's action set.
A budgeted action is one invocation of an LLM or KG tool. The outer
\texttt{retrieve\_relation} call may also charge its initial or expansion
lookahead batch as a logical KG action, while backend subqueries inside that
batch share the batch charge. Constraint evaluation over materialized evidence, local filtering, memory
updates, and final answer publication through End are local operations and
consume no action. The budget $T_{\max}$ covers initial planning and all
subsequent execution attempts, including repeated calls after failures.
Actions are counted per invocation rather than per returned entity
or edge. Detailed accounting rules are provided in
Appendix~\ref{app:pseudocode}.

\section{Method}
\label{sec:method}
\begin{figure}[t]
    \centering
    \includegraphics[width=\linewidth]{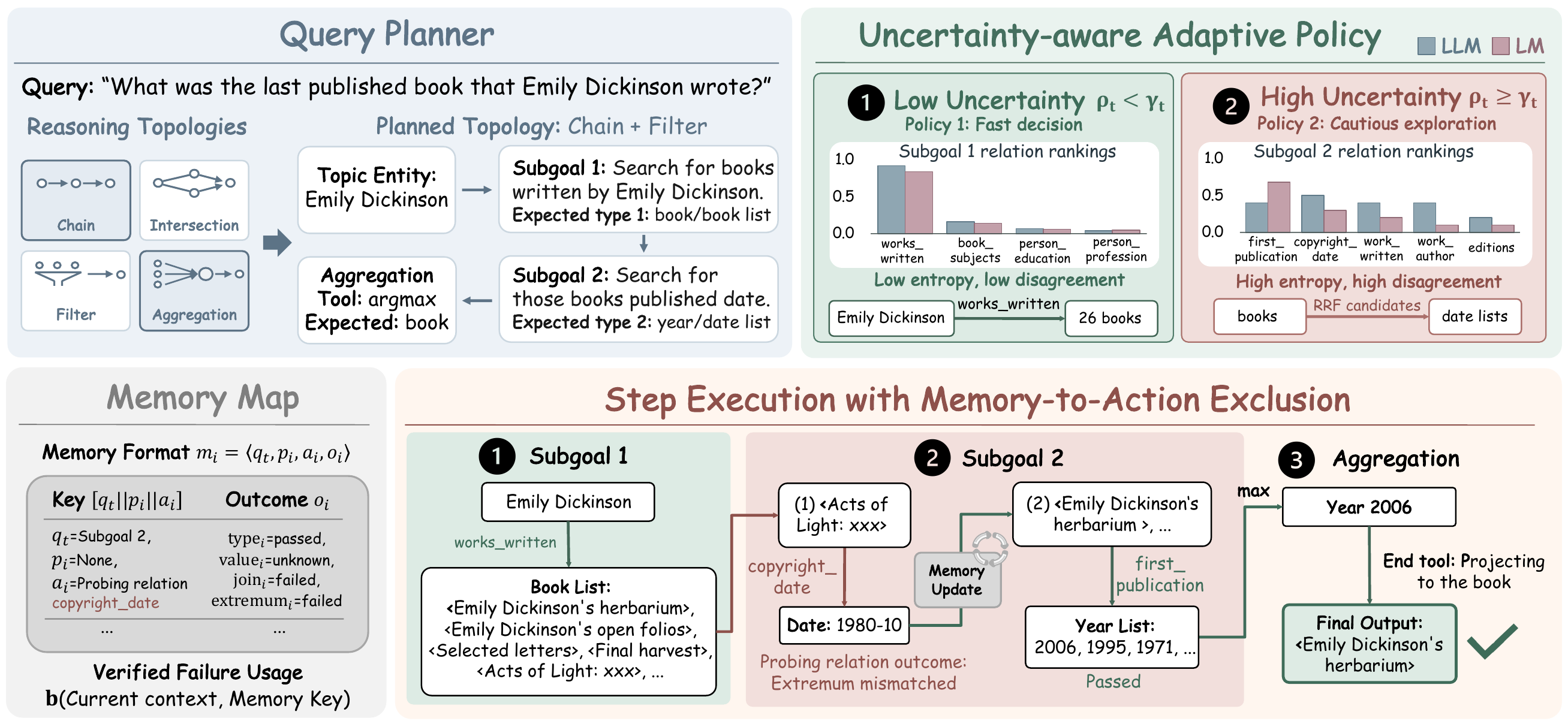}
    \caption{Query planning, uncertainty-guided exploration, and retry
    exclusions in \method. The Memory Map shows an action and its outcome.
    On retry, the executor checks each candidate traversal's key against
    the exclusion set $E$ (Section~\ref{subsec:step_execution}).}
    \label{fig:workflow}
\end{figure}

In this section, we present \method, which couples adaptive exploration 
with retry-scoped exact traversal exclusions for KG reasoning.
As shown in Figure~\ref{fig:workflow}, the query planner decomposes
a query into subgoals with explicit requirements.
The executor then adapts exploration to relation uncertainty
and records verified traversal failures for the current retry checkpoint.
This reduces unnecessary inspection and repeated unproductive
exploration while preserving valid actions under a limited action budget.

\subsection{Query Planner}
\label{subsec:query_planner}
Adaptive exploration requires stable semantic objectives for assessing
uncertainty in stepwise relation selection, while reusing execution outcomes
needs explicit requirements for interpreting observations in context.
To provide those, we prompt the LLM as a controllable query planner to decompose a 
$q$ into an ordered sequence of $n$ subgoals, each pairing a subquestion
with execution instructions:
\begin{equation}
\Pi=\operatorname{Decompose}(q)
=\bigl\langle(q_t,I_t)\bigr\rangle_{t=1}^{n}.
\label{eq:planner-plan}
\end{equation}
Here $t$ indexes planned subgoals, and $\Pi_t=(q_t,I_t)$ pairs a
subquestion $q_t$ with instructions $I_t$ specifying its inputs, operations, 
and output requirements. Inputs reference topic entities or outputs of 
earlier subgoals. The operation instructions specify which intermediate results 
to filter, aggregate, count, or intersect. Requirements address entity participants, 
property comparisons, extrema, and expected output types. 

\subsection{Step Execution}
\label{subsec:step_execution}
At subgoal $t$, the executor resolves the inputs in $I_t$ and maintains
the current execution state $p$. A subgoal may require several actions,
such as retrieval, scoring, filtering, or counting. For each action $a_i$,
the executor records the pre-action state $p_i$ and checks the result
against the applicable requirements in $I_t$ to obtain $o_i$.
The index $i$ identifies an action record. A separate counter $c$ tracks
budgeted calls across planning and all attempts for the query.
One lookahead batch can yield several action records for a single charge.

\textbf{Retry-Scoped Exact Exclusion.}
Each query starts with an empty set $E$ of excluded traversal keys.
At subgoal $t$, a candidate traversal $a$ has key
\[
 k_t(a) = \bigl(t,S(a),d(a),r(a)\bigr),
\]
where $S(a)$ is the sorted source-entity set, $d(a)\in\{\mathrm{out},\mathrm{in}\}$
is the direction, and $r(a)$ is the relation. Including $t$ limits each
exclusion to its subgoal. On retry, the executor checks that the plan and
saved checkpoint share the same chain fingerprint
(Appendix~\ref{app:memory-checkpoint}). The key omits the subgoal text,
execution prefix, and requirements.

For a traversal $a$, the exclusion predicate is
\begin{equation}
\operatorname{RetryExcluded}_t(a,E)
=\mathbf{1}\{k_t(a)\in E\}.
\label{eq:memory-fail}
\end{equation}
The predicate is zero for all other actions. The admissible action set is
\begin{equation}
\widehat{\mathcal{A}}(q_t,p,I_t,E)=\left\{
 a\in\mathcal{A}(q_t,p,I_t):
 \operatorname{RetryExcluded}_t(a,E)=0
\right\}.
\label{eq:filtered-actions}
\end{equation}
Filtering is local and consumes neither an action nor a retry.
LLM and KG calls used to obtain new evidence remain budgeted.

\textbf{Relation Candidate Filtering.}
For relation selection, the LLM and local LM rankers first score $r\in R_t$,
the relations retrieved from $\mathcal{G}$ for the subgoal $q_t$.
The LLM assigns an independent relevance score
$w^{\text{llm}}_t(r)\in[0,1]$ without normalizing scores across relations.
A local LM, such as BGE-M3~\citep{chen2024bgem3}, computes the cosine
similarity $w_t^{\mathrm{lm}}(r)$ between the query and relation embeddings.
Let $a(r)\in\mathcal{A}(q_t,p,I_t)$ denote the specific traversal action
for relation $r$. Relation filtering applies Equation~(\ref{eq:filtered-actions})
to each ranker $v\in\{\mathrm{llm},\mathrm{lm}\}$:
\begin{equation}
L_t^v=\left\{
r\in\operatorname{TopK}_{w_t^v}(R_t):
a(r)\in\widehat{\mathcal{A}}(q_t,p,I_t,E)
\right\}.
\label{eq:filtered-candidates}
\end{equation}
Here, $\operatorname{TopK}_{w_t^v}$ selects the original top-$K$ relations. 
Their union $L_t^{\mathrm{u}}=L_t^{\mathrm{llm}}\cup L_t^{\mathrm{lm}}$
contains only candidates that pass the current retry-exclusion filter.
For a nonempty union, we normalize the existing scores once to obtain
the routing distributions over $r\in L_t^{\mathrm{u}}$:
\begin{equation}
P_t^{\mathrm{u}}(r)=\frac{w_t^{\mathrm{llm}}(r)}
{\sum_{r'\in L_t^{\mathrm{u}}}w_t^{\mathrm{llm}}(r')},
\qquad
Q_t^{\mathrm{u}}(r)=\frac{\exp(w_t^{\mathrm{lm}}(r)/\tau)}
{\sum_{r'\in L_t^{\mathrm{u}}}\exp(w_t^{\mathrm{lm}}(r')/\tau)}.
\label{eq:distributions}
\end{equation}
Here $\tau=0.1$. A zero denominator yields the uniform distribution on 
$L_t^{\mathrm{u}}$.
The lists and routing quantities are computed for each relation decision
within $q_t$.

\textbf{Uncertainty-Aware Relation Adaptive Policy.}
Semantic uncertainty determines whether a relation decision needs additional 
graph search. To present the uncertainty, we combine the entropy of the LLM's  
ranking distribution, with cross-ranker disagreement measured by normalized 
Jensen--Shannon divergence(JSD) \citep{lin1991divergence}:
\begin{equation}
H_t =-\frac{\sum_{r\in L_t^{\mathrm{u}}}P_t^{\mathrm{u}}(r)\ln P_t^{\mathrm{u}}(r)}{\ln |L_t^{\mathrm{u}}|},
\quad J_t =\frac{\operatorname{JSD}(P_t^{\mathrm{u}}\,\|\,Q_t^{\mathrm{u}})}{\ln 2}, \quad
\rho_t =w_H H_t+(1-w_H)J_t,
\label{eq:uncertainty}
\end{equation}
where $w_H\in[0,1]$ controls the contribution of entropy. 
Both $H_t$ and $J_t$ are normalized to $[0,1]$, so $\rho_t\in[0,1]$. 
When $|L_t^{\mathrm{u}}|=1$, both $H_t$ and $J_t$ are zero.
As a conservative heuristic, we slightly lower the escalation threshold 
$\gamma_t$ when the filtered relation union is large. This reduces the 
ratio of the \policyone when more alternatives must be distinguished 
and gives structural inspection a greater opportunity to resolve the 
uncertainty.
\begin{equation}
\gamma_t=\max\left(0.05,\gamma_0-0.05
\min\left(1,\frac{\log |L_t^{\mathrm{u}}|}{\log 20}\right)\right),
\quad \gamma_0=0.35.
\label{eq:threshold}
\end{equation}
Section~\ref{sec:hyperparameters} analyzes the impact of the base threshold
$\gamma_0$ and candidate size $K$ on reasoning quality and efficiency through
hyperparameter sensitivity experiments.

For a nonempty candidate union $L_t^{\mathrm{u}}$, the executor chooses
\policyone when $\rho_t<\gamma_t$, LLM scores are available, and
$L_t^{\mathrm{llm}}\ne\emptyset$.
\policyone directly selects the highest-scoring relation from
$L_t^{\mathrm{llm}}$. All other nonempty cases use \policytwo,
while an empty union invokes the retry procedure.

If an action selected by \policyone fails, the executor first records
any verified failure that satisfies Equation~(\ref{eq:memory-merge}).
When the action and retry budgets permit, the executor
restarts the current subgoal from its saved checkpoint, consuming
one retry. It rebuilds the candidate lists and filters out exact traversals
that match the retry-exclusion key. With candidates remaining, the next
relation decision uses \policytwo regardless of whether the conditions
for \policyone are satisfied.

Once invoked, \policytwo computes reciprocal rank fusion (RRF) over the two
filtered lists:
\begin{equation}
F_t(r)=\sum_{v\in\{\text{llm},\text{lm}\}}
\frac{\mathbf{1}\{r\in L_t^v\}}{k_0+\operatorname{rank}_{L_t^v}(r)},
\quad r\in L_t^{\mathrm{u}},\quad k_0=60.
\label{eq:rrf}
\end{equation}
The fused scores define the working shortlist
$\hat{L}_t^{\mathrm{u}}=\operatorname{TopK}_{F_t}(L_t^{\mathrm{u}})$,
which contains at most $K$ candidates in descending RRF order.

Guided by $I_t$, \policytwo probes candidates in descending RRF order
to inspect reachable entities, required values, and task-relevant
continuations. After each verified failure, the executor updates $E$
using Equation~(\ref{eq:memory-merge}) and filters the shortlist using
Equation~(\ref{eq:filtered-actions}).
Vacancies are filled from the remaining union in RRF order subject to 
the updated filter and the action budget.
Thus, inspection changes candidate admissibility without changing
the RRF scores of surviving candidates.
Probing stops when every remaining shortlist entry has been
inspected or the action budget runs out.

For a nonempty candidate list under the active policy,
the uncertainty-aware relation selection is 
\begin{equation}
r=\begin{cases}
\displaystyle\arg\max_{r'\in L_t^{\mathrm{llm}}}
w_t^{\mathrm{llm}}(r'), & \text{\policyone},\\
\displaystyle\arg\max_{r'\in\hat{L}_t^{\mathrm{u}}}
F_t(r'), & \text{\policytwo}.
\end{cases}
\label{eq:execution-selection}
\end{equation}
\policytwo caches the remaining candidates in RRF order together
with their decision context. If the updated shortlist $\hat{L}_t^{\mathrm{u}}$
is empty, the executor invokes a retry if the action and retry budgets permit.

\textbf{Retry and Execution Completion.}
If execution fails or no admissible action remains, the executor retries
$\Pi_t$ when the action and retry budgets permit. Completed subgoals
remain fixed. The executor restores $p$ from checkpoint $\hat{p}_{t-1}$,
where $\hat{p}_0$ is the initial state. It retains the updated set $E$, the counter $c$,
and the attempt history. Each query permits at most two restorations
across all subgoals.
A subgoal completes only when all operations in $I_t$ are finished
and its grounded output satisfies every requirement.
The executor binds this output to dependent subgoals and saves
the next checkpoint $\hat{p}_{t}$.
Once all subgoals are complete, End publishes the grounded answer locally
without consuming an action, even when $c=T_{\max}$. The executor returns
$\emptyset$ if a required call would exceed the budget or no admissible
continuation remains after a retry.

\subsection{Retry Exclusion Update}
Before executing or probing a traversal $a_i$, the executor captures
$k_t(a_i)$ in state $p_i$. It then uses the validation result $o_i$
to update the exclusion set in place.
\begin{equation}
E\gets
\begin{cases}
E\cup\{k_t(a_i)\}, & \text{if } o_i \text{ verifies a violation of an applicable requirement},\\
E, & \text{otherwise}.
\end{cases}
\label{eq:memory-merge}
\end{equation}
The executor retains $E$ across checkpoint restorations and clears it
when the query ends.

Changing the subgoal text changes the chain fingerprint and prevents
checkpoint reuse. A change in the execution prefix or requirements can
leave both the fingerprint and $k_t(a_i)$ unchanged. In that case, the executor
still excludes the traversal even if it would now satisfy the requirements
(Appendix~\ref{app:context-change-memory}).

%% file: sections/experiments.tex
\section{Experiments}
\label{sec:experiments}

We address three research questions.
\textbf{RQ1:} How does \method compare with existing methods in answer quality
and inference efficiency across two frozen LLM backbones?
\textbf{RQ2:} How do \policytwo, the combined uncertainty signal, and
action-based memory affect answer quality and execution cost?
\textbf{RQ3:} How do the uncertainty threshold, entropy weight, action budget,
and candidate budget affect answer quality and efficiency?

\subsection{Experimental setup}
\label{sec:experimental-setup}

\textbf{Datasets.}
We use CWQ \citep{talmor2018cwq}, WebQSP \citep{yih2016webqsp}, and GrailQA
\citep{gu2021beyond}. The main comparison uses fixed 400-question subsets
from the CWQ test split, the WebQSP test split, and the GrailQA development
split. The question manifests, split provenance, and scoring coverage are part
of the released evaluation protocol and are described in Appendix~\ref{app:datasets}.

\textbf{Baselines.}
We compare \method with 16 baselines from three categories:
(1) LLM-only prompting methods, (2) fine-tuned KGQA systems,
and (3) training-free KG agents. Details are in Appendix~\ref{app:baselines}.

\textbf{Evaluation Metrics.}
\label{sec:evaluation-protocol}
We report overlap Hits@1, macro F1, token use, and end-to-end latency.
Hits@1 is an any-gold-hit measure: a question scores one when the predicted
answer set has a non-empty intersection with the gold answer set. All returned
answers are tied at rank one, so this is an overlap measure rather than a
ranked-list metric. Per-question F1 is the harmonic mean of set precision and
set recall, and macro F1 is the arithmetic mean of per-question F1 values.
Tokens are input plus output tokens per attempted question, reported in
thousands; cached input tokens are included once in the provider-reported
input count. Latency is end-to-end wall-clock seconds per attempted question,
including budget stops and other failed records. Hits@1 and macro F1 use the
same all-question denominator, assigning an empty prediction to a failed
record. Percentiles are reported only where a table explicitly shows them.
Appendix~\ref{app:main-results-details} reports the component token counts and
latency aggregation.

\textbf{Implementations.}
\method, prompting methods, and training-free KG agents share two frozen
backbones: \texttt{deepseek-v4-flash} and \texttt{gpt-5.6-luna},
with BGE-M3 as local LM.
All training-free KG agents receive the same topic entities and a default
budget of 15 actions per question. Each agent retains its own stopping
rules. Each LLM call or KG tool invocation counts as one action.
During relation retrieval, we count each lookahead batch, including
any expansion batch, as one additional action regardless of how many
backend queries it contains (Appendix~\ref{app:pseudocode}).
Fine-tuned results are taken from the original papers and retain their
original backbones and evaluation protocols.
Section~\ref{sec:hyperparameters} demonstrates the detailed settings.

\subsection{Main Results}
\label{sec:main-results}

Table~\ref{tab:main-results} compares answer quality and token use on CWQ,
WebQSP, and GrailQA. For each dataset, the prompting methods and
training-free agents share the same 400 questions across three runs.
We rank agents separately for each backbone and dataset.
\textbf{Bold} and \underline{underlining} indicate the best and second-best
values, respectively.

\begin{table*}[t]
\caption{KGQA results. Tokens are in thousands per question.
A dash denotes an unreported result.}
\label{tab:main-results}
\centering
\small
\setlength{\tabcolsep}{2.5pt}
\renewcommand{\arraystretch}{1.15}
\setlength{\heavyrulewidth}{0.75pt}
\setlength{\lightrulewidth}{0.35pt}
\setlength{\cmidrulewidth}{0.35pt}
\resizebox{\linewidth}{!}{
\begin{tabular}{l*{9}{r}}
\toprule
\textbf{Method} & \multicolumn{3}{c}{\textbf{CWQ}}
& \multicolumn{3}{c}{\textbf{WebQSP}}
& \multicolumn{3}{c}{\textbf{GrailQA}} \\
\cmidrule(lr){2-4}\cmidrule(lr){5-7}\cmidrule(lr){8-10}
 & Hits@1 (\%) $\uparrow$ & F1 (\%) $\uparrow$ & Tokens $\downarrow$
 & Hits@1 (\%) $\uparrow$ & F1 (\%) $\uparrow$ & Tokens $\downarrow$
 & Hits@1 (\%) $\uparrow$ & F1 (\%) $\uparrow$ & Tokens $\downarrow$ \\
\hline
\rowcolor{gray!10}
\multicolumn{10}{c}{\itshape LLM-Prompting Methods} \\
\hline
\multicolumn{10}{l}{\itshape\texttt{deepseek-v4-flash}} \\
\quad IO Prompt \citeyearpar{brown2020language} & 49.17 & 43.07 & 1.857 & 50.25 & 41.26 & 0.728 & 38.17 & 32.89 & 1.873 \\
\quad CoT \citeyearpar{wei2022chainofthought} & 51.25 & 46.62 & 0.383 & 52.00 & 49.37 & 0.201 & 39.67 & 33.46 & 0.302 \\
\quad SC \citeyearpar{wang2023selfconsistency} & 52.50 & 48.44 & 2.586 & 59.58 & 53.15 & 1.332 & 44.50 & 42.62 & 2.008 \\
\hline
\multicolumn{10}{l}{\itshape\texttt{gpt-5.6-luna}} \\
\quad IO Prompt \citeyearpar{brown2020language} & 51.25 & 46.97 & 0.740 & 59.58 & 58.98 & 0.265 & 39.00 & 34.21 & 0.554 \\
\quad CoT \citeyearpar{wei2022chainofthought} & 53.75 & 48.14 & 1.000 & 60.33 & 59.33 & 0.309 & 40.25 & 37.85 & 0.647 \\
\quad SC \citeyearpar{wang2023selfconsistency} & 54.58 & 49.81 & 4.907 & 62.50 & 62.34 & 1.669 & 44.00 & 41.67 & 3.931 \\
\hline
\rowcolor{gray!10}
\multicolumn{10}{c}{\itshape Finetuned Methods} \\
\hline
\quad RoG \citeyearpar{luo2024reasoning} & 62.6 & 56.2 & - & 85.7 & 70.8 & - & - & - & - \\
\quad GNN-RAG \citeyearpar{mavromatis2025gnnrag} & 66.8 & 59.4 & - & 85.7 & 71.3 & - & - & - & - \\
\quad EffiQA \citeyearpar{dong2025effiqa} & 69.5 & - & - & 82.9 & - & - & 78.4 & - & - \\
\quad PARoG \citeyearpar{shi2026plananswerrefineongraph} & 79.3 & - & 7.399 & 91.2 & - & 5.254 & 87.1 & - & 3.358 \\
\quad DAMR \citeyearpar{wang2026damr} & 78.0 & 75.1 & 9.266 & 94.0 & 81.7 & 3.931 & - & - & - \\
\quad EoG \citeyearpar{yan2026exploreongraph} & 86.6 & 77.9 & - & 92.8 & 81.3 & - & 92.1 & 90.6 & - \\
\quad ISP-KGR \citeyearpar{song2026interactive} & 75.4 & 71.8 & - & 86.3 & 84.1 & - & - & - & - \\
\quad GraphWalker \citeyearpar{xu2026graphwalker} & 79.6 & 74.2 & - & 91.5 & 88.6 & - & 86.3 & 84.4 & - \\
\hline
\rowcolor{gray!10}
\multicolumn{10}{c}{\itshape Training-free Agentic Methods} \\
\hline
\multicolumn{10}{l}{\itshape\texttt{deepseek-v4-flash}} \\
\quad KG-Agent-API \citeyearpar{jiang2025kgagent} & 63.75 & 56.48 & 73.012 & 76.25 & 68.38 & 32.749 & 62.33 & 57.88 & 37.273 \\
\quad PoG \citeyearpar{chen2024pog} & 73.58 & 65.94 & 34.681 & 74.33 & 65.56 & 11.301 & 79.17 & 73.53 & 13.437 \\
\quad DoG \citeyearpar{ma2025dog} & 70.25 & 57.65 & \textbf{12.602} & 83.75 & 74.38 & 11.951 & 74.08 & 69.69 & \textbf{5.762} \\
\quad SoG \citeyearpar{sun2026sog} & \underline{80.25} & \underline{72.57} & 40.141 & \textbf{85.67} & \textbf{75.16} & 39.533 & \underline{82.67} & \underline{76.74} & 24.740 \\
\quad VoG \citeyearpar{zhao2026vog} & 78.33 & 66.93 & 17.275 & 80.17 & 72.38 & \underline{9.732} & 80.25 & 74.72 & 14.235 \\
\rowcolor{blue!12}
\quad \method (Ours) & \textbf{81.58} & \textbf{75.21} & \underline{14.724} & \underline{85.50} & \underline{74.78} & \textbf{7.988} & \textbf{84.58} & \textbf{78.21} & \underline{6.596} \\
\specialrule{\lightrulewidth}{\aboverulesep}{0pt}
\multicolumn{10}{l}{\itshape\texttt{gpt-5.6-luna}} \\
\quad KG-Agent-API \citeyearpar{jiang2025kgagent} & 66.33 & 56.85 & 58.150 & 78.17 & 69.65 & 30.667 & 65.33 & 60.24 & 34.243 \\
\quad PoG \citeyearpar{chen2024pog} & 72.17 & 62.29 & 33.530 & 75.42 & 66.53 & 18.584 & 79.75 & 74.28 & 26.482 \\
\quad DoG \citeyearpar{ma2025dog} & 71.67 & 59.47 & 17.480 & 83.58 & 75.71 & \underline{9.738} & 80.25 & 74.81 & \textbf{6.323} \\
\quad SoG \citeyearpar{sun2026sog} & \underline{78.92} & \textbf{71.15} & 42.250 & \underline{86.58} & \underline{76.48} & 11.351 & \underline{83.25} & \underline{77.15} & 11.380 \\
\quad VoG \citeyearpar{zhao2026vog} & 75.25 & 64.26 & \textbf{11.578} & 82.17 & 74.65 & 10.362 & 79.42 & 72.62 & 16.374 \\
\rowcolor{blue!12}
\quad \method (Ours) & \textbf{80.42} & \underline{70.96} & \underline{12.140} & \textbf{86.67} & \textbf{77.16} & \textbf{6.751} & \textbf{85.42} & \textbf{79.02} & \underline{6.414} \\
\bottomrule
\end{tabular}%
}
\end{table*}

\textbf{Answer Quality and Cost.}
With \texttt{gpt-5.6-luna}, \method has the highest F1 among training-free
agents on WebQSP and GrailQA and ranks second to SoG on CWQ.
Compared with SoG, \method uses 71.3\%, 40.5\%, and 43.6\% fewer tokens
on CWQ, WebQSP, and GrailQA, respectively.
The corresponding Hits@1 differences in Table~\ref{tab:main-results} are
1.50, 0.09, and 2.17 percentage points in favor of \method.
The small gap on WebQSP alone does not establish a reliable ranking.

On CWQ, \method uses 4.9\% more tokens than VoG. On GrailQA, it uses
1.4\% more than DoG. In both comparisons, its Hits@1 is 5.17 points higher.
\method has the lowest latency among GPT-based KG agents on all three datasets
(Appendix~\ref{app:main-results-details}).

\textbf{Consistency Across Backbones.}
With \texttt{deepseek-v4-flash}, \method leads the training-free agents
in both Hits@1 and F1 on CWQ and GrailQA. On WebQSP, \method trails SoG
by 0.17 points in Hits@1 and 0.38 points in F1 while using 79.8\% fewer
tokens. With both backbones, the prompting baselines use fewer tokens
than \method but achieve lower F1.

\subsection{Ablation study}
\label{sec:ablation}

The ablations in Tables~\ref{tab:adaptive-ablation-quality}
and~\ref{tab:adaptive-ablation-efficiency} use the full training splits
of CWQ (27,639 questions), WebQSP (3,098), and GrailQA (44,337).
We report means and standard deviations over three runs.
Appendix~\ref{app:uncertainty-ablation} reports the entropy-only and JSD-only ablations.

\textbf{Uncertainty Routing and Failure Exclusion.}
\textit{w/o Uncertainty Routing} chooses randomly between \policyone and
\policytwo at each eligible relation decision. The comparison does not
hold the \policytwo usage rate or inference cost fixed
(Appendix~\ref{app:random-routing}).
\textit{w/o Failure Exclusion} keeps feedback from failed attempts in
context but disables the retry exclusion filter.
\textit{w/o Both} combines these changes.
Both single ablations lower Hits@1 and F1 and increase mean latency on each dataset.
Token use falls on CWQ and WebQSP but rises on GrailQA.
Removing both gives the lowest quality among the factorial variants and increases 
tokens and latency throughout.
Exclusion improves Hits@1 more with uncertainty routing than with random routing.
The additional gains are 4.89, 7.00, and 10.32 percentage points on CWQ, WebQSP, 
and GrailQA, respectively.

Probing uncertain relations may reveal that a traversal violates a subgoal
requirement. The executor records the key of the failed traversal and skips
candidates with that key on retry.

\textbf{Context-change diagnostic.}
We varied the subgoal text, execution prefix, and requirements one at a
time in a deterministic test (Appendix~\ref{app:context-change-memory}).
All three replays matched the stored key. Only the subgoal change prevented
checkpoint reuse. The filter excluded both eligible replays (2/2).
The test does not measure the effect on end-to-end answer quality.

\textbf{Effect of Filtering on Routing.}
\textit{Unfiltered Routing} computes $H_t$, $J_t$, and $\gamma_t$ before retry-exclusion filtering.
Compared with the full method, Hits@1 and F1 decrease while token use increases on all three datasets.
Latency decreases slightly on CWQ but increases on WebQSP and GrailQA.
These results support filtering candidates before deciding whether to explore.

\begin{table*}[t]
\caption{Answer quality of the ablations and controls on the full training splits.}
\label{tab:adaptive-ablation-quality}
\centering
\scriptsize
\setlength{\tabcolsep}{4.5pt}
\resizebox{\linewidth}{!}{%
\begin{tabular}{lcccccc}
\toprule
& \multicolumn{2}{c}{\textbf{CWQ}}
& \multicolumn{2}{c}{\textbf{WebQSP}}
& \multicolumn{2}{c}{\textbf{GrailQA}} \\
\cmidrule(lr){2-3}\cmidrule(lr){4-5}\cmidrule(lr){6-7}
\textbf{Variant}
& \textbf{Hits@1} & \textbf{F1}
& \textbf{Hits@1} & \textbf{F1}
& \textbf{Hits@1} & \textbf{F1} \\
\midrule
\multicolumn{7}{l}{\textit{Factorial Ablations}} \\
\addlinespace[2pt]
\textbf{\method (Full)}
& $\mathbf{80.42 \pm 0.29}$ & $\mathbf{70.96 \pm 0.52}$
& $\mathbf{86.69 \pm 0.45}$ & $\mathbf{77.16 \pm 0.27}$
& $\mathbf{85.43 \pm 0.13}$ & $\mathbf{79.02 \pm 0.19}$ \\
w/o Uncertainty Routing
& $73.01 \pm 1.24$ & $60.81 \pm 0.95$
& $75.96 \pm 2.58$ & $64.02 \pm 1.63$
& $72.45 \pm 0.95$ & $62.28 \pm 1.16$ \\
w/o Failure Exclusion
& $67.15 \pm 0.63$ & $56.81 \pm 0.45$
& $71.96 \pm 0.95$ & $61.33 \pm 1.09$
& $69.29 \pm 1.26$ & $58.75 \pm 0.85$ \\
w/o Both
& $64.63 \pm 1.34$ & $52.34 \pm 1.42$
& $68.23 \pm 0.58$ & $58.34 \pm 0.69$
& $66.63 \pm 0.67$ & $53.58 \pm 1.68$ \\
\midrule
\multicolumn{7}{l}{\textit{Mechanism Controls}} \\
\addlinespace[2pt]
Unfiltered Routing
& $74.33 \pm 1.36$ & $58.64 \pm 0.92$
& $79.87 \pm 1.21$ & $66.28 \pm 0.87$ 
& $75.21 \pm 1.13$ & $64.11 \pm 1.62$ \\
\bottomrule
\end{tabular}
}%
\end{table*}

\begin{table*}[t]
\caption{Inference cost of the ablations and controls on the full training splits.}
\label{tab:adaptive-ablation-efficiency}
\centering
\scriptsize
\setlength{\tabcolsep}{4.0pt}
\resizebox{\linewidth}{!}{%
\begin{tabular}{lcccccc}
\toprule
& \multicolumn{2}{c}{\textbf{CWQ}}
& \multicolumn{2}{c}{\textbf{WebQSP}}
& \multicolumn{2}{c}{\textbf{GrailQA}} \\
\cmidrule(lr){2-3}\cmidrule(lr){4-5}\cmidrule(lr){6-7}
\textbf{Variant}
& \textbf{Tokens} (k) & \textbf{Latency} (s)
& \textbf{Tokens} (k) & \textbf{Latency} (s)
& \textbf{Tokens} (k) & \textbf{Latency} (s) \\
\midrule
\multicolumn{7}{l}{\textit{Factorial Ablations}} \\
\addlinespace[2pt]
\textbf{\method (Full)}
& $12.14 \pm 0.33$ & $37.19 \pm 1.46$
& $6.75 \pm 0.01$ & $21.61 \pm 1.38$
& $6.41 \pm 0.07$ & $24.69 \pm 1.87$ \\
w/o Uncertainty Routing
& $10.49 \pm 0.88$ & $46.92 \pm 2.36$
& $4.27 \pm 0.35$ & $23.74 \pm 1.24$
& $6.63 \pm 0.42$ & $29.86 \pm 1.57$ \\
w/o Failure Exclusion
& $11.98 \pm 0.22$ & $42.84 \pm 1.94$
& $6.27 \pm 0.31$ & $26.53 \pm 1.26$
& $8.59 \pm 0.53$ & $37.65 \pm 2.11$ \\
w/o Both
& $15.49 \pm 0.96$ & $58.92 \pm 1.36$
& $7.27 \pm 0.67$ & $30.74 \pm 1.78$
& $10.63 \pm 0.83$ & $52.86 \pm 2.69$ \\
\midrule
\multicolumn{7}{l}{\textit{Mechanism Controls}} \\
\addlinespace[2pt]
Unfiltered Routing
& $12.44 \pm 0.57$ & $36.26 \pm 1.45$
& $6.92 \pm 0.68$ & $22.33 \pm 1.96$ 
& $8.71 \pm 0.43$ & $40.45 \pm 2.01$ \\
\bottomrule
\end{tabular}
}%
\end{table*}

\subsection{Hyperparameters}
\label{sec:hyperparameters}

We select the defaults using Hits@1 and macro F1 on the complete training sets and fix them before final evaluation.
The defaults are $\gamma_0=0.35$, $w_H=0.50$, $T_{\max}=15$, and $K=10$.
We vary $\gamma_0$ and $w_H$ separately over $\{0.20,0.35,0.50,0.65,0.80\}$.
We test $T_{\max}\in\{10,15,20\}$ and $K\in\{5,10,15\}$.
Each sweep changes one parameter and keeps the others at their defaults.

\begin{figure}[H]
\centering
\includegraphics[width=\textwidth]{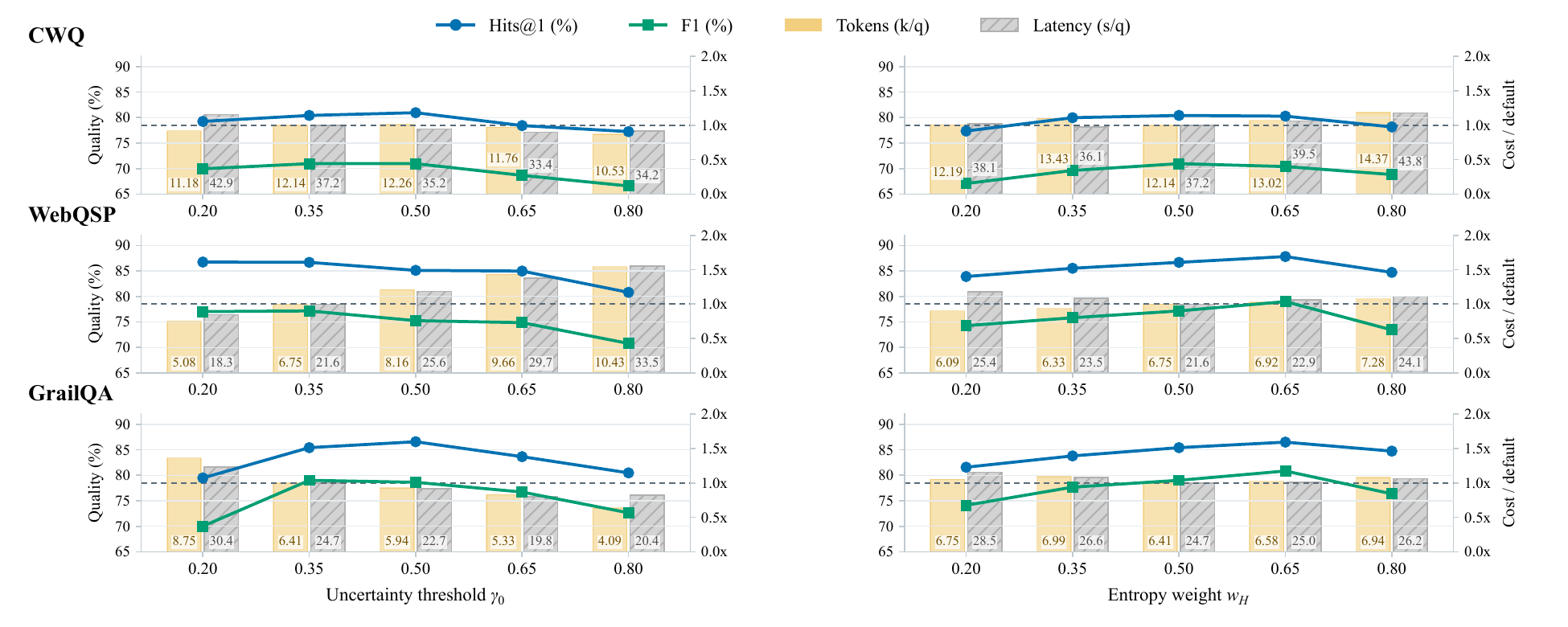}
\caption{Hyperparameter sensitivity to $\gamma_0$ (left) and $w_H$ (right).
Lines show Hits@1 and F1 (left axes).
Bars show tokens and latency relative to their dataset-specific defaults
(right axes). The dashed line marks the default cost ($1.0\times$).}
\label{fig:hyperparameter-sensitivity}
\end{figure}

\textbf{Uncertainty Threshold.}
On CWQ, $\gamma_0=0.35$ and $0.50$ tie for the highest F1 at 70.96\%
(Figure~\ref{fig:hyperparameter-sensitivity}). On WebQSP and GrailQA,
F1 peaks at the default threshold of $0.35$.
On WebQSP, Hits@1 rises from 86.69\% at the default to a peak of 86.75\%
at $\gamma_0=0.20$. Token use falls by 24.7\% and F1 by 0.13 points.
On GrailQA, Hits@1 rises from 85.43\% to a peak of 86.59\% at
$\gamma_0=0.50$, with 7.5\% fewer tokens and a 0.39-point drop in F1.

\textbf{Entropy Weight.}
Both Hits@1 and F1 peak at $w_H=0.65$ on WebQSP and GrailQA.
Relative to $w_H=0.50$, Hits@1 increases by 1.14 percentage points on
WebQSP and 1.08 on GrailQA. F1 rises by 1.83 points on both datasets,
with token use increasing by 2.5\% and 2.7\%, respectively.
On CWQ, both metrics peak at $w_H=0.50$, which gives equal weight to
entropy and ranker disagreement.

\textbf{Action Limit and Candidate Count.}
Appendix~\ref{app:budget-sensitivity} shows that increasing $T_{\max}$ from 
15 to 20 raises CWQ F1 by 1.37 percentage points, but increases token use 
and latency by 55.7\% and 56.7\%.
CWQ's longer reasoning paths may make extra actions more useful.
Questions in WebQSP and GrailQA usually need at most 10 actions.
Increasing $T_{\max}$ to 20 or $K$ to 15 on these datasets improves 
F1 by at most 0.72 percentage points while increasing both costs.
These results suggest that extra actions are more useful for questions 
requiring longer reasoning, but larger budgets do not always give a 
better balance between quality and cost.

%% file: sections/appendix.tex
\section{Reproduction Details}
\label{app:reproduction}

\begin{table}[htbp]
\caption{Default relation policy settings used in the experiments.}
\label{tab:router-defaults}
\centering
\scriptsize
\begin{tabular}{lll}
\toprule
Symbol / Descriptions & Value & Role \\
\midrule
$\gamma_0$ / uncertainty threshold & 0.35 & Base escalation threshold \\
$T_{\max}$ / max actions & 15 & Action budget per query \\
$K$ / candidate top-$K$ & 10 & Per-ranker and working shortlist \\
$\tau$ & 0.1 & LM ranker softmax temperature \\
$k_0$ & 60 & RRF rank constant \\
$w_H$ / entropy weight & 0.5 & JS weight is $1-w_H=0.5$ \\
\bottomrule
\end{tabular}
\end{table}

\subsection{Method Pseudocode}
\label{app:pseudocode}
Algorithm~\ref{alg:aog} summarizes the inference procedure in
Section~\ref{sec:method}, using the defaults in
Table~\ref{tab:router-defaults} and the notation defined in the main text.
RRF uses ranks in the filtered lists $L_t^v$, as specified in
Equation~(\ref{eq:rrf}). Routing distributions are computed once per decision.
New probe evidence updates admissibility without recomputing $F_t$.

The executor selects actions from
$\widehat{\mathcal{A}}(q_t,p,I_t,E)$ in Equation~(\ref{eq:filtered-actions}).
Only traversals have keys in $E$. The filter leaves all other actions
available and consumes neither an action nor a retry.
An unavailable required action invokes retry only within the remaining budgets.

\textbf{Action budget accounting.}
Each LLM or KG tool invocation counts as one action. A KG tool call counts
once regardless of the number of entities, relations, or triples it returns.
One LLM call that scores the candidate relation set also counts as one action.
It is not counted again as a separate ranking action. The accompanying local
LM scoring does not increase any action. It is an internal computation of the
ranking procedure. Constraint evaluation over materialized evidence, local
filtering, retry-exclusion updates, local aggregation, and final answer
publication through End consume no action.

Local normalization, uncertainty computation, rank fusion, and retry-exclusion operations
add no actions. Selecting a relation from existing scores also
adds no action. Expanding along that relation requires a KG tool call and
counts as one action. Retrieving relations, scoring them with one LLM call,
and expanding along the selected relation are considered as three actions.
An additional LLM call for action selection is counted separately. The outer
\texttt{retrieve\_relation} invocation is one KG action. Its initial
lookahead probe and any configured expansion probe are charged as separate
logical KG-batch actions. Backend subqueries used to materialize one charged
batch do not increment the counter again.

\textbf{Budget enforcement and retries.}
The counter $c$ starts at zero before planning. Before each LLM call,
KG tool invocation, or charged lookahead batch, the executor checks
$c<T_{\max}$ and increments $c$ once, regardless of success. If a required
call would exceed the budget, the query returns $\emptyset$ without a retry.
Local operations can still run at $c=T_{\max}$. In particular, if the last
allowed call completes the task, End publishes the answer at no action cost.

Restoring a checkpoint is a local state operation and adds no action.
It still consumes one of the permitted checkpoint retries.
Calls made during the restarted attempt are counted normally.
Planner calls leave retry-exclusion state unchanged.
They precede validation against subgoal requirements.

\textbf{Shared execution protocol.}
For each action record $i$ at subgoal $t$, the executor captures the
current state $p_i\gets p$ and, for a traversal $a_i$, its key $k_t(a_i)$.
The checks in Appendix~\ref{app:tool-validation} produce $o_i$.
The executor applies Equation~(\ref{eq:memory-merge}) to each traversal
before updating $p$ or restoring a checkpoint. Only verified failures add
keys to $E$. Local validation consumes no action. Any additional KG calls
for validation follow the same budget rule.

A subgoal completes only after all operations in $I_t$ finish and its
grounded output meets every requirement. Each query permits at most two
checkpoint retries across all subgoals. A failed \policyone action records
any verified failure before retry and requires \policytwo at the first
relation decision of the new attempt. This requirement is consumed at that
decision, not applied to every later decision.

\textbf{Baseline alignment.}
The implementations of training-free KG baselines use the same rules at
their LLM and tool invocation boundaries. 
These baselines are tried to keep the same action accounting and budget checks,
but equal action budgets do not strictly ensure equal computational cost.
Therefore, token usage and end-to-end latency are important metrics to show the cost.

\begin{algorithm}[H]
\caption{\method. Uncertainty-Aware Relation Adaptive Policy with Retry Exclusion}
\label{alg:aog}
\small
\begin{algorithmic}[1]
\Require Query $q$, KG $\mathcal{G}$, action budget $T_{\max}$, router settings in Table~\ref{tab:router-defaults}
\Ensure Grounded answer, or $\emptyset$ if execution cannot be completed within budget
\Statex \textbf{Budget rule.} Before each LLM call, KG tool call, or lookahead batch, return $\emptyset$ if $c\geq T_{\max}$. Otherwise increment $c$ once for the call or batch. Local operations, including \texttt{End}, leave $c$ unchanged.
\Statex \textbf{Execution rule.} Apply Eq.~(\ref{eq:filtered-actions}) to select actions and Eq.~(\ref{eq:memory-merge}) to update $E$ after traversal checks.
\State Initialize $c\gets0$, $E\gets\emptyset$, and the retry count to zero. Save the initial state as $\hat{p}_0$
\State Obtain $\Pi\gets\operatorname{Decompose}(q)$ under the shared budget. Count each planner attempt.
\If{no valid plan is obtained} \State \Return $\emptyset$ \EndIf
\For{$t=1,\ldots,n$}
  \State $p\gets\hat{p}_{t-1}$ and resolve the inputs specified by $I_t$
  \While{$\Pi_t$ is unfinished}
    \State Clear any previously selected action
    \If{the next operation requires relation selection}
      \State Retrieve $R_t$ through a budgeted KG tool call
      \State Obtain $w_t^{\mathrm{llm}}$ through budgeted LLM calls. Compute $w_t^{\mathrm{lm}}$ locally.
      \State Form $L_t^v$ for each ranker using Eq.~(\ref{eq:filtered-candidates})
      \State $L_t^{\mathrm{u}}\gets L_t^{\mathrm{llm}}\cup L_t^{\mathrm{lm}}$
      \If{$L_t^{\mathrm{u}}\ne\emptyset$}
        \State Compute $P_t^{\mathrm{u}},Q_t^{\mathrm{u}},\rho_t,\gamma_t$ by Eqs.~(\ref{eq:distributions})--(\ref{eq:threshold})
        \If{$\rho_t<\gamma_t$, LLM scores are available, $L_t^{\mathrm{llm}}\ne\emptyset$, and no retry requires \policytwo}
          \State $r\gets\arg\max_{r'\in L_t^{\mathrm{llm}}}w_t^{\mathrm{llm}}(r')$ and $a\gets a(r)$ \Comment{\policyone}
        \Else \Comment{\policytwo}
          \State Consume any pending retry requirement to use \policytwo
          \State Compute $F_t$ by Eq.~(\ref{eq:rrf}) using ranks in $L_t^{\mathrm{llm}}$ and $L_t^{\mathrm{lm}}$
          \State $\hat{L}_t^{\mathrm{u}}\gets\operatorname{TopK}_{F_t}(L_t^{\mathrm{u}})$ \Comment{Keep $F_t$ fixed during probing}
          \While{$\hat{L}_t^{\mathrm{u}}$ has an uninspected entry and $c<T_{\max}$}
            \State $r\gets$ highest-RRF uninspected entry of $\hat{L}_t^{\mathrm{u}}$
            \State Probe $r$, validate the evidence, update $E$, and mark $r$ inspected
            \State Retain shortlist entries with $a(r)\in\widehat{\mathcal{A}}(q_t,p,I_t,E)$
            \State Refill with admissible entries from $L_t^{\mathrm{u}}$ by RRF, up to $K$ if budget permits
          \EndWhile
          \If{$c\geq T_{\max}$} \State \Return $\emptyset$ \Comment{Traversal requires a KG call} \EndIf
          \If{$\hat{L}_t^{\mathrm{u}}\ne\emptyset$}
            \State $r\gets\arg\max_{r'\in\hat{L}_t^{\mathrm{u}}}F_t(r')$ and $a\gets a(r)$
            \State Cache $\hat{L}_t^{\mathrm{u}}\setminus\{r\}$ in RRF order with the current decision context
          \EndIf
        \EndIf
      \EndIf
    \Else
      \State Select $a\in\widehat{\mathcal{A}}(q_t,p,I_t,E)$ for the required operation in $I_t$
    \EndIf
    \While{an action $a$ is selected and $a\notin\widehat{\mathcal{A}}(q_t,p,I_t,E)$}
      \State Exclude $a$ and select the next candidate for the same operation
    \EndWhile
    \If{an action $a$ has been selected}
      \State Execute $a$, validate its result, and update $E$ using the shared protocol
      \If{execution succeeds without a verified applicable violation}
        \State Update $p$ with the observed result
        \State \textbf{continue}
      \EndIf
    \EndIf
    \If{no admissible continuation remains after a retry} \State \Return $\emptyset$ \EndIf
    \If{$c\geq T_{\max}$ or two retries have already been used} \State \Return $\emptyset$ \EndIf
    \State Restore $p\gets\hat{p}_{t-1}$ and consume one retry for the unfinished subgoal
    \State Retain $E$, $c$, and attempt histories, then rebuild candidates for the restored context
    \State Require \policytwo at the next relation decision when retry follows a failed \policyone action
  \EndWhile
  \State Bind the completed output to dependent subgoals and save $\hat{p}_t\gets p$
\EndFor
\State \Return the grounded answer via \texttt{End} \Comment{Local, even when $c=T_{\max}$}
\end{algorithmic}
\end{algorithm}

\subsection{Experimental Environment and Repeated Runs}
\label{app:runtime-protocol}
Unless explicitly noted otherwise, each experiment run by this work,
including the main evaluation, ablations and hyperparameter sensitivity analysis, 
uses \texttt{run=3} with random seeds $\{1,2,3\}$. The software
environment uses Python 3.12. Experiments run on one NVIDIA RTX A6000 GPU with
48~GB of memory. The LM ranker is loaded on this GPU, query planner and 
LLM ranker decisions are made through the configured external LLM API.

\Needspace{10\baselineskip}
\subsection{Prompt Templates and Schema}
\label{app:planner-prompt}
The query planner decides whether to answer a question directly or to
decompose it into dependent steps or independent branches. The following
instructions summarize the decomposition rules.

{\scriptsize
\begin{schemaframe}[frametitle={Prompt Template: Query Decomposition}]
\begin{verbatim}
Decompose the query when the answer requires a dependent
intermediate result, independent branches, threshold filtering, an
aggregation, or multiple named entities with distinct reasoning roles.
Write one sub-question per step. Use depends_on to refer to the
preceding step whose EntitySet the current step consumes.
Keep CVT physical hops inside a single semantic subgoal. When gold
topics are available, use topic_ref and let the runtime bind the EntitySet.
Use project to retrieve related entities, filter for a literal constraint,
and aggregate for argmax, argmin, or count. Omit the property field.
Use count only as the final step, after constructing the complete set.
\end{verbatim}
\end{schemaframe}
}

A direct plan contains one projection. A decomposed plan can pass the
output of one step to the next or intersect the results of independent
chains. The executor binds the first input from \texttt{start} and each
later input from \texttt{depends\_on}.

Consider the question ``How many books did Emily Dickinson write?''
Here, \texttt{topic\_1} already identifies Emily Dickinson, so the planner
leaves \texttt{entities} and \texttt{entity\_refs} empty. The first step
retrieves the books and the second counts the distinct books in that set.

{\scriptsize
\begin{schemaframe}[frametitle={Query Planner Output: Count Example}]
\begin{verbatim}
{
  "strategy": "decompose",
  "reason_code": "aggregate",
  "entities": {},
  "chains": [
    {
      "entity_refs": [],
      "start": {"topic_ref": "topic_1"},
      "steps": [
        {
          "id": "c1s1",
          "sub_question": "Which books did Emily Dickinson write?",
          "operation": {"type": "project"}
        },
        {
          "id": "c1s2",
          "sub_question": "How many of those books are there?",
          "depends_on": "c1s1",
          "operation": {"type": "aggregate", "operator": "count"}
        }
      ]
    }
  ],
  "post_operation": {"type": "aggregate"}
}
\end{verbatim}
\end{schemaframe}
}

\Needspace{14\baselineskip}
Only a filter takes a literal value. It supports $=$, $>$, $\geq$, $<$,
and $\leq$. The filter below selects books published after 2000.

{\scriptsize
\begin{schemaframe}[frametitle={Operation Examples: Filter and Aggregation}]
\begin{verbatim}
filter:  {"type":"filter", "operator":">", "value":"2000"}
argmax:  {"type":"aggregate", "operator":"argmax"}
argmin:  {"type":"aggregate", "operator":"argmin"}
count:   {"type":"aggregate", "operator":"count"}
\end{verbatim}
\end{schemaframe}
}

For a filter or an extremum, the executor uses the sub-question to select
the comparison property from the relations available for the candidates.
The \texttt{count} operation returns the cardinality of the current EntitySet
without a further KG lookup. In the example, \texttt{post\_operation} identifies
aggregation as the last non-projection operation.

\textbf{Executable requirements.}
The executor resolves the planner fields into the requirements in $I_t$
before applying the checks in Appendix~\ref{app:tool-validation}.
Table~\ref{tab:validation-requirements} specifies the inputs to each check.
Type names and property descriptions must resolve to KG identifiers or
supported literal types. Entity references resolve to the IDs bound by
\texttt{topic\_ref} or earlier subgoal outputs. An unresolved mapping leaves
the affected check unknown rather than producing a semantic guess.

The schema illustrates projection, literal filtering, and aggregation.
A join requirement additionally identifies the participant role and bound
entity, or the branch outputs and shared variable to be matched.
\texttt{depends\_on} supplies an input dependency, not an equality constraint
by itself. The comparison set for an extremum is the input EntitySet obtained 
by executing the preceding plan steps over the KG, not an entity set predicted 
by the planner.

\begin{table}[htbp]
\caption{Executable requirements and tool-based checks for the four components of $o_i$.}
\label{tab:validation-requirements}
\centering
\small
\setlength{\tabcolsep}{4pt}
\renewcommand{\arraystretch}{1.12}
\begin{tabular}{@{}>{\raggedright\arraybackslash}p{0.12\linewidth}
>{\raggedright\arraybackslash}p{0.38\linewidth}
>{\raggedright\arraybackslash}p{0.44\linewidth}@{}}
\toprule
Component & Requirement resolved from $I_t$ & Evidence and programmatic check \\
\midrule
Type & Expected output type of the current subgoal
& Check the returned structure or KG type evidence against the required type. \\
Value & Resolved comparison property, filter \texttt{operator}, and literal \texttt{value}
& Retrieve the property values and compare normalized literals using the specified operator. \\
Join & Required entity IDs and participant roles, or branch outputs sharing a variable
& Match the resolved bindings or compute the required join or intersection over entity IDs. \\
Extremum & \texttt{argmax} or \texttt{argmin}, the resolved comparison property, and the input EntitySet
& Compare the candidate's property value with values in the specified comparison set. \\
\bottomrule
\end{tabular}
\end{table}

\subsection{LLM Relation-Ranker Prompt and Output Schema}
\label{app:ranker-contract}
The LLM ranker receives the subquestion and the complete candidate list. 
Candidate relations are sorted and rendered with compact numeric indices. 
Repeated dotted prefixes are factored only for display, without losing the 
mapping to the complete relation. The full prompt is:

{\scriptsize
\begin{schemaframe}[frametitle={Prompt Template: LLM Relation Ranking}]
\begin{verbatim}
Please evaluate how relevant each knowledge graph relation is to 
answering the given question.
Use only the question and the given relation list. Assign every relation 
an independent continuous relevance weight. Equal relevance may share the same
weight. Do not normalize the weights into a distribution.
Predicates are grouped as `shared.prefix: index=suffix`. The complete predicate
for an item is `shared.prefix.suffix`. `(no-prefix)` items use suffix as-is.
Assign every numeric index exactly one independent relevance weight in [0, 1]
and use only numeric index strings as JSON keys. The weights are independent
and do not need to sum to 1.

Question: <question>
Indexed candidate predicates:
<complete indexed candidate list>

Reply ONLY with JSON matching the output schema below.
\end{verbatim}
\end{schemaframe}
}

\Needspace{12\baselineskip}
The expected ranker output uses the following schema:

{\scriptsize
\begin{schemaframe}[frametitle={Output Schema: LLM Relation Ranking}]
\begin{verbatim}
{
  "scores": {
    "0": <float in [0, 1]>,
    "1": <float in [0, 1]>,
    ...,
    "<n-1>": <float in [0, 1]>
  }
}
\end{verbatim}
\end{schemaframe}
}

The response must contain every numeric index exactly once, must contain no
unknown index, and must use finite numeric values in $[0,1]$. The values are
independent scores, not probabilities, so they are not required to sum to one.
If the first response is invalid JSON or violates the schema,
the ranker makes one repair attempt within the remaining action budget.

Before policy selection, Equation~(\ref{eq:filtered-candidates}) filters
each ranker's original top-$K$ list to obtain $L_t^{\mathrm{llm}}$ and
$L_t^{\mathrm{lm}}$. A shared relation uses the same check result in both lists.
This is the traversal-specific application of
Equation~(\ref{eq:filtered-actions}). Verified failures from executed actions
and probes have already updated retry-exclusion state through the shared execution protocol.
Filtering reuses exact traversal exclusions within the current retry state.
It makes no additional KG or LLM calls and retains candidates whose relevant
checks are unknown.
The retained entries keep their original scores and relative order.
Their positions in the filtered lists define the ranks in
Equation~(\ref{eq:rrf}).
Both rankers' scores are normalized once over the filtered union
$L_t^{\mathrm{u}}$, without calling either ranker again.
Missing, negative, or non-finite LLM scores contribute zero.
If all retained LLM scores are zero, the distribution is uniform over this union.
LM similarities are converted with a softmax temperature $\tau>0$.
Normalized entropy and JSD are zero for a singleton union.
JSD is computed from the normalized distributions and clipped to $[0,1]$.
An empty union bypasses routing.
It triggers a retry if the action and retry budgets permit.
Otherwise, execution terminates. Both $\rho_t$ and $\gamma_t$ use the filtered
union. For a nonempty union, \policyone selects directly from
$L_t^{\mathrm{llm}}$ when its routing conditions hold and no retry requires
\policytwo. All other nonempty cases use \policytwo.

\subsection{Tool-Based Constraint Validation}
\label{app:tool-validation}
Validation is an executor operation, not a separate LLM self-verification
stage. KG tools supply factual evidence, while Constraint tools and local
programmatic checks evaluate the applicable requirements in $I_t$.
The interface is
\[
o_i=\operatorname{Validate}\bigl(\operatorname{result}(a_i),I_t,p_i\bigr),
\]
where $p_i$ is the captured pre-action context and
$\operatorname{result}(a_i)$ denotes the observed execution evidence,
including any tool error and coverage information.
The function returns the four validation components listed below without an LLM correctness judgment.

Each applicable check evaluates only the requirements assigned to the
current action and output stage. An intermediate entity need not satisfy
the final answer type, and gathering candidates does not yet require
selecting an extremum. Joint requirements are checked for the same
candidate and consistent participant bindings.
The components have the following meanings:
\begin{itemize}
  \item \texttt{passed}: error-free evidence establishes that all applicable
  requirements within the component hold.
  \item \texttt{failed}: error-free evidence establishes a violation of at
  least one applicable requirement within the component.
  \item \texttt{unknown}: the component is applicable, but unresolved
  requirements, insufficient evidence, or tool errors prevent a conclusion.
  \item \texttt{not\_applicable}: the component has no requirement to check
  for the current action.
\end{itemize}

\Needspace{5\baselineskip}
A condition is marked \texttt{failed} only when the evidence shows that it
is not satisfied. If the condition requires at least one match, finding none
in a limited sample leaves the result \texttt{unknown}. Likewise, a join is
considered empty only when no match is found after checking all relevant
entity bindings or running an exact join query.
Extremum checks use the input EntitySet obtained by executing the plan over 
the KG. Finding a higher value in this set disproves a proposed maximum, 
while finding a lower value disproves a proposed minimum. Confirming that 
a candidate is the maximum or minimum requires checking the entire set or 
running an exact aggregate query over it.
These checks establish compliance with $I_t$, not the correctness of the
planner's interpretation of the original question.

\subsection{Retry Exclusions and Checkpoint State}
\label{app:memory-checkpoint}
The executor maintains one exclusion set $E$ per query. At subgoal $t$,
each traversal $a$ has the key
\[
k_t(a)=\bigl(t,S(a),d(a),r(a)\bigr),
\]
where $S(a)$ is the sorted source-entity set, $d(a)$ is the traversal
direction, and $r(a)$ is the relation. The executor captures the key before
execution. After a verified failure, it logs the action and tool name and
adds the key to $E$. The key omits the subgoal text, execution prefix,
and requirements.
The executor can restore checkpoints at most twice per query. Each
restoration requires a matching chain fingerprint, which lists each
step's identifier, input, and subquestion in plan order.

Filtering checks this exact key before selecting another traversal. It is a
local state operation and consumes no action. New LLM or KG calls after a
restoration consume the remaining budget under the action rules in
Appendix~\ref{app:pseudocode}. A query returns $\emptyset$ if a required call
would exceed the budget or if no admissible continuation remains. End is local
answer publication and consumes no action.

\subsubsection{Context-change diagnostic}
\label{app:context-change-memory}
In a deterministic test without API calls, we recorded one failed traversal
and replayed it while varying one field at a time. The unchanged traversal
matched the stored key. Changing the step index, source entity, direction,
or relation prevented a match. Changing the subgoal text, execution prefix,
or requirements preserved the match in all three cases.

The change in subgoal text altered the chain fingerprint and prevented
checkpoint reuse. Changing the execution prefix or the required answer type
(from person to location) preserved the fingerprint. The filter excluded
both eligible replays (2/2). We count these as false exclusions at the key
level because the semantic context changed. The test does not establish
whether either traversal would have succeeded or how often such exclusions
affect end-to-end accuracy.

\subsection{Lookahead Implementations}
\label{app:structural-lookahead}

\policytwo initializes its working shortlist as
$\hat{L}_t^{\mathrm{u}}=\operatorname{TopK}_{F_t}(L_t^{\mathrm{u}})$
from the already filtered union. The RRF scores use ranks in the filtered
lists $L_t^v$ according to Equation~(\ref{eq:rrf}) and remain fixed during
probing for the current decision.
Programmatic checks are reused while context and evidence remain unchanged.
After a failed \policyone action triggers a retry, candidate lists are 
reconstructed for the restored subgoal-entry state before \policytwo
resumes. Retained observations are reused only in the same restored subgoal-entry state.

New observations are collected through neighbor sampling,
next-relation recording, and second-hop type checks.
\policytwo probes the shortlist in descending RRF order rather than stopping
at the first surviving candidate. Each probe records
sampled neighbors, literal availability, a preferred traversal direction,
possible compound value type (CVT) continuations, and a bounded set of
next-hop predicates. It also records the inspection scope and coverage status.
We first collect an initial neighbor sample for each shortlisted candidate. 
Additional neighbors are sampled only when the candidate ranks highly under 
RRF and the initial evidence is insufficient to assess it.

Probe evidence is processed using the validation and retry-exclusion update rules
in Appendices~\ref{app:tool-validation} and~\ref{app:memory-checkpoint}.
Verified traversal failures update $E$ through Equation~(\ref{eq:memory-merge}).
The executor then filters the shortlist using the updated retry-exclusion state,
retaining only entries whose traversal actions belong to
$\widehat{\mathcal{A}}(q_t,p,I_t,E)$.

Within the remaining action budget, vacancies are filled in RRF order.
Each replenished candidate is filtered using the updated retry-exclusion state before
probing. Final relation selection follows
Equation~(\ref{eq:execution-selection}), while retry and termination
follow Appendix~\ref{app:memory-checkpoint}.
Probing reserves no actions for subsequent KG calls. If probing exhausts
the budget, the executor returns $\emptyset$ because traversing the
selected relation still requires a KG call (Appendix~\ref{app:pseudocode}).

\subsection{Datasets}
\label{app:datasets}
\textbf{CWQ} contains complex questions constructed from WebQuestions through
composition, conjunction, comparative, and superlative operations
\citep{talmor2018cwq}. Its official split contains 27,639 training, 3,519
validation (val), and 3,531 test questions. The main comparison in
Tables~\ref{tab:main-results} and~\ref{tab:main-results-details} uses the
fixed 400-question CWQ test subset described in the Evaluation Protocol.

\textbf{WebQSP} provides natural-language questions paired with semantic
parses over Freebase \citep{yih2016webqsp}, with 3,098 training and 1,639 test
questions. It primarily tests one or two-hop reasoning with additional
constraints. The main comparison uses the fixed 400-question WebQSP test
subset described in the Evaluation Protocol.

\textbf{GrailQA} contains 64,331 questions, split into 44,337 training, 6,763
development, and 13,231 test questions \citep{gu2021beyond}. It evaluates
i.i.d., compositional, and zero-shot generalization, including unseen
combinations of known schema elements and unseen schema elements. The main
comparison uses the fixed 400-question GrailQA development subset described
in the Evaluation Protocol. The complete test split remains separate because
its answers and logical forms are hidden.

The ablations in Section~\ref{sec:ablation} use the complete training
splits. Some supplementary comparisons use fixed subsets identified by
their question manifests. In particular, the embedding study in
Appendix~\ref{app:embedding-sensitivity} uses 400 questions per dataset.

\subsection{Gold Edge Evaluation}
\label{app:gold-edge-evaluation}
\textbf{Gold Edge Hits@1/5/10} measures the coverage of annotated directed
relations in the top-$k$ candidate lists, and \textbf{Gold Edge MRR@10}
measures how highly those relations are ranked. Gold paths are aligned
monotonically to the recorded relation decisions, without reusing a decision
within a path. For gold edge $e$ of question $q$, let $s_{q,e}$ be its rank in
the aligned candidate list, with $s_{q,e}=\infty$ for a missing or unreached
edge. For the $m_q$ annotated edges being evaluated, we compute
\begin{align}
\operatorname{EdgeHits@}k(q)
&=\frac{1}{m_q}\sum_{e=1}^{m_q}\mathbf{1}[s_{q,e}\leq k],
\quad k\in\{1,5,10\},\\
\operatorname{EdgeMRR@10}(q)
&=\frac{1}{m_q}\sum_{e=1}^{m_q}
\frac{\mathbf{1}[s_{q,e}\leq 10]}{s_{q,e}}.
\end{align}
Missing ranks contribute zero. These question-level scores are macro-averaged
over questions with evaluable gold paths. Alternative WebQSP parses use the 
best-aligned valid path, whereas jointly required paths in compositional queries 
are all scored. Strict matching requires both predicate identity and traversal 
direction. Any inverse-aware variant additionally accepts schema-certified inverse
predicates with reversed direction and is reported separately. Edge Hits and
MRR both lie in $[0,1]$ before scaling. In the tables, their means and standard
deviations are multiplied by 100 to report percentages, and higher is better for both.
IO Prompt, CoT, and SC have no relation ranking, so their edge metrics are not 
applicable. These metrics diagnose relation retrieval, not the correctness of 
the final answer.

\section{Baselines}
\label{app:baselines}

We divide the baselines into three categories: LLM-only prompting,
fine-tuned KGQA systems, and training-free KG agents.

\subsection{LLM-only methods}
\begin{itemize}
    \item \textbf{IO Prompt} (\citep{brown2020language}): It performs few-shot prompting
    by input-output pair examples without any reasoning steps.
    \item \textbf{Chain-of-Thought (CoT)} (\citep{wei2022chainofthought}): It prompts LLMs to produce 
    step-by-step reasoning steps to obtain a final answer. 
    \item \textbf{Self-Consistency (SC)} (\citep{wang2023selfconsistency}): This approach samples 
    multiple reasoning chains from the same CoT prompt and aggregates their final answers by majority voting.
\end{itemize}

\subsection{Finetuned methods}
\begin{itemize}
    \item \textbf{RoG} (\citep{luo2024reasoning}): It fine-tunes an LLM to
    generate relation-path plans, retrieves matching KG paths, and uses the
    retrieved evidence to produce a final answer.
    \item \textbf{GNN-RAG} (\citep{mavromatis2025gnnrag}): It trains a
    query-conditioned graph neural retriever to identify answer candidates
    and extracts paths connecting them to topic entities.
    \item \textbf{Plan-Answer-Refine-on-Graph (PARoG)} (\citep{shi2026plananswerrefineongraph}):
    It trains a structured planner to decompose non-linear questions and uses
    retrieved graph evidence to refine tentative subanswers.
    \item \textbf{DAMR} (\citep{wang2026damr}): It combines Monte Carlo tree
    search with a context-aware path scorer updated through pseudo-path
    feedback during inference.
    \item \textbf{Explore-on-Graph (EoG)} (\citep{yan2026exploreongraph}): It
    performs supervised fine-tuning on long graph-reasoning trajectories and
    further optimizes exploration using outcome and path-refined rewards.
    \item \textbf{ISP-KGR} (\citep{song2026interactive}): It trains an
    interactive semantic parser through reinforcement learning to construct
    and execute logical clauses over the KG.
    \item \textbf{GraphWalker} (\citep{xu2026graphwalker}): It initializes
    graph-tool reasoning with a synthetic trajectory curriculum and refines
    this capability through reinforcement learning.
    \item \textbf{EffiQA} (\citep{dong2025effiqa}): It pairs an LLM planner
    with a smaller graph executor, using fine-grained entity types to prune
    relations and entities and reflection to replan failed or oversized searches.
\end{itemize}

\subsection{Training-free methods}
\begin{itemize}
    \item \textbf{KG-Agent-API} (\citep{jiang2025kgagent}): This adaptation
    replaces KG-Agent's fine-tuned controller with a general-purpose LLM API
    while retaining its planner, KG tools, execution feedback, and memory.
    It is not a reproduction of the original learned checkpoint and must not
    load task-specific KG-Agent weights, supervised trajectories, or
    task-trained auxiliary checkpoints.
    \item \textbf{Plan-on-Graph (PoG)} (\citep{chen2024pog}): It decomposes
    complex questions into structured subgoals to guide KG exploration and
    uses reasoning memory, reflection, and backtracking to revise the plan
    when retrieved evidence is insufficient.
    \item \textbf{Debate-on-Graph (DoG)} (\citep{ma2025dog}): It uses multiple
    LLM agents to propose, inspect, and critique graph-grounded reasoning paths,
    simplifying unresolved questions and reconciling evidence through debate.
    \item \textbf{Search-on-Graph (SoG)} (\citep{sun2026sog}): It prompts a
    tool-using LLM to iteratively inspect local graph neighborhoods and select
    promising continuations until sufficient evidence is collected or the
    search budget is exhausted.
    \item \textbf{Verify-on-Graph (VoG)} (\citep{zhao2026vog}): It verifies
    predicted observations against retrieved KG triples and uses this evidence
    to correct unsupported assumptions and update its reasoning plan.
\end{itemize}

\section{Extended Results}

\subsection{Additional Metrics}
\label{app:main-results-details}

Table~\ref{tab:main-results-details} complements Table~\ref{tab:main-results}
with separate input and output token counts and mean latency. It uses
the same methods and groups. Prompting and training-free results are means
over three runs. Fine-tuned entries retain the original papers' aggregation.
Within each backbone-specific agentic block, the best and second-best values
are shown in \textbf{bold} and \underline{underlined}, respectively.
Dataset coverage is specified in Appendix~\ref{app:datasets}.
Output token means are derived by subtracting the input token means in this
table from the total token means in Table~\ref{tab:main-results}.
Missing values remain unreported when this difference cannot be computed.
Year-only citations identify the baseline publications.
The KG-Agent-API citation refers to the
original KG-Agent method rather than a separately published API adaptation.

\begin{table}[H]
\caption{Inference cost comparison on KGQA datasets. Input and output token
counts are in thousands per question. Latency is in seconds per question.
Methods are grouped by evaluation family, with the corresponding backbone
shown as a sub-row before each backbone-specific block. ``-'' denotes an
unreported result. AoG rows are shaded for readability.}
\label{tab:main-results-details}
\centering
\small
\setlength{\tabcolsep}{8pt}
\renewcommand{\arraystretch}{1.15}
\setlength{\heavyrulewidth}{0.75pt}
\setlength{\lightrulewidth}{0.35pt}
\setlength{\cmidrulewidth}{0.35pt}
\resizebox{\linewidth}{!}{%
\begin{tabular}{l*{9}{r}}
\toprule
\textbf{Method} & \multicolumn{3}{c}{\textbf{CWQ}}
& \multicolumn{3}{c}{\textbf{WebQSP}}
& \multicolumn{3}{c}{\textbf{GrailQA}} \\
\cmidrule(lr){2-4}\cmidrule(lr){5-7}\cmidrule(lr){8-10}
 & In. $\downarrow$ & Out. $\downarrow$ & Latency $\downarrow$
 & In. $\downarrow$ & Out. $\downarrow$ & Latency $\downarrow$
 & In. $\downarrow$ & Out. $\downarrow$ & Latency $\downarrow$ \\
\hline
\rowcolor{gray!10}
\multicolumn{10}{c}{\itshape LLM-Prompting Methods} \\
\hline
\multicolumn{10}{l}{\itshape\texttt{deepseek-v4-flash}} \\
\quad IO Prompt \citeyearpar{brown2020language} & 0.827 & 1.030 & 16.022 & 0.510 & 0.218 & 5.842 & 0.404 & 1.469 & 16.962 \\
\quad CoT \citeyearpar{wei2022chainofthought} & 0.121 & 0.262 & 4.272 & 0.124 & 0.077 & 2.116 & 0.122 & 0.180 & 3.377 \\
\quad SC \citeyearpar{wang2023selfconsistency} & 1.923 & 0.663 & 10.283 & 1.162 & 0.170 & 5.842 & 0.811 & 1.197 & 8.236 \\
\hline
\multicolumn{10}{l}{\itshape\texttt{gpt-5.6-luna}} \\
\quad IO Prompt \citeyearpar{brown2020language} & 0.157 & 0.583 & 12.750 & 0.144 & 0.121 & 6.203 & 0.155 & 0.399 & 9.232 \\
\quad CoT \citeyearpar{wei2022chainofthought} & 0.175 & 0.825 & 17.162 & 0.122 & 0.187 & 5.687 & 0.126 & 0.521 & 14.026 \\
\quad SC \citeyearpar{wang2023selfconsistency} & 0.833 & 4.074 & 48.743 & 0.719 & 0.950 & 14.617 & 0.823 & 3.108 & 34.154 \\
\hline
\rowcolor{gray!10}
\multicolumn{10}{c}{\itshape Finetuned Methods} \\
\hline
\quad RoG \citeyearpar{luo2024reasoning} & - & - & - & - & - & - & - & - & - \\
\quad GNN-RAG \citeyearpar{mavromatis2025gnnrag} & - & - & - & - & - & - & - & - & - \\
\quad EffiQA \citeyearpar{dong2025effiqa} & - & - & - & - & - & - & - & - & - \\
\quad PARoG \citeyearpar{shi2026plananswerrefineongraph} & 7.1107 & 0.2883 & - & 5.0123 & 0.2417 & - & 3.1809 & 0.1771 & - \\
\quad DAMR \citeyearpar{wang2026damr} & - & - & - & - & - & - & - & - & - \\
\quad EoG \citeyearpar{yan2026exploreongraph} & - & - & - & - & - & - & - & - & - \\
\quad ISP-KGR \citeyearpar{song2026interactive} & - & - & - & - & - & - & - & - & - \\
\quad GraphWalker \citeyearpar{xu2026graphwalker} & - & - & - & - & - & - & - & - & - \\
\hline
\rowcolor{gray!10}
\multicolumn{10}{c}{\itshape Training-free Agentic Methods} \\
\hline
\multicolumn{10}{l}{\itshape\texttt{deepseek-v4-flash}} \\
\quad KG-Agent-API \citeyearpar{jiang2025kgagent} & 47.124 & 25.888 & \underline{39.741} & 28.523 & 4.226 & 27.045 & 26.374 & 10.899 & 125.342 \\
\quad PoG \citeyearpar{chen2024pog} & 29.371 & 5.310 & 243.240 & 9.273 & 2.028 & 44.556 & 8.760 & 4.677 & 95.957 \\
\quad DoG \citeyearpar{ma2025dog} & \textbf{8.302} & 4.300 & \textbf{22.441} & 10.873 & \textbf{1.078} & \underline{16.858} & \textbf{4.188} & \underline{1.574} & \underline{35.645} \\
\quad SoG \citeyearpar{sun2026sog} & 38.108 & \underline{2.033} & 45.581 & 37.148 & 2.385 & 35.253 & 22.867 & 1.873 & 54.337 \\
\quad VoG \citeyearpar{zhao2026vog} & 15.273 & \textbf{2.002} & 123.235 & \textbf{5.273} & 4.459 & 52.381 & 11.324 & 2.911 & 82.382 \\
\rowcolor{blue!12}
\quad \method (Ours) & \underline{12.534} & 2.190 & 41.356 & \underline{6.283} & \underline{1.705} & \textbf{12.711} & \underline{6.305} & \textbf{0.291} & \textbf{11.393} \\
\specialrule{\lightrulewidth}{\aboverulesep}{0pt}
\multicolumn{10}{l}{\itshape\texttt{gpt-5.6-luna}} \\
\quad KG-Agent-API \citeyearpar{jiang2025kgagent} & 48.220 & 9.930 & 229.349 & 27.964 & 2.703 & 79.151 & 32.642 & 1.601 & 93.246 \\
\quad PoG \citeyearpar{chen2024pog} & 30.310 & 3.220 & 211.052 & 17.366 & 1.218 & 128.709 & 23.134 & 3.348 & 148.284 \\
\quad DoG \citeyearpar{ma2025dog} & \textbf{9.220} & 8.260 & 63.352 & 8.764 & 0.974 & 30.962 & \textbf{5.503} & 0.820 & 33.327 \\
\quad SoG \citeyearpar{sun2026sog} & 41.050 & \textbf{1.200} & \underline{41.628} & 10.806 & \textbf{0.545} & \underline{28.570} & 10.910 & \textbf{0.470} & \underline{30.374} \\
\quad VoG \citeyearpar{zhao2026vog} & \underline{9.398} & 2.180 & 118.821 & \underline{7.827} & 2.535 & 50.824 & 12.362 & 4.012 & 85.861 \\
\rowcolor{blue!12}
\quad \method (Ours) & 10.812 & \underline{1.328} & \textbf{37.194} & \textbf{6.0678} & \underline{0.6832} & \textbf{21.610} & \underline{5.724} & \underline{0.690} & \textbf{24.690} \\
\bottomrule
\end{tabular}%
}
\end{table}

\subsection{Limits of the Random Routing Control}
\label{app:random-routing}
The random control in Section~\ref{sec:ablation} has the same action limit
per question as \method. We did not match the two policies on the fraction
of decisions that invoke \policytwo or on inference cost. On WebQSP, switching
from \method to random routing reduced mean token use from 6.75k to 4.27k
per question but increased mean latency from 21.61 to 23.74 seconds
(Table~\ref{tab:adaptive-ablation-efficiency}). The comparison therefore
leaves open whether uncertainty-guided routing improves answer quality
at the same \policytwo usage rate and inference cost.

\subsection{Uncertainty Signal Ablations}
\label{app:uncertainty-ablation}

Tables~\ref{tab:uncertainty-ablation-quality} and~\ref{tab:uncertainty-ablation-efficiency}
compare the combined signal with entropy-only and JSD-only uncertainty.
We use the metrics from Section~\ref{sec:ablation} and report means and
standard deviations over three runs.
Within each table, the best and second-best means in each column are shown
in \textbf{bold} and \underline{underlined}, respectively.
We repeat the full method for comparison.

Both single-signal variants reduce Hits@1 and F1 and increase tokens on all three datasets.
JSD-only routing also increases mean latency throughout.
Entropy-only routing is 5.9\% faster on CWQ and 9.0\% faster on WebQSP,
but sacrifices answer quality and token efficiency.
Entropy captures ambiguity within the LLM ranking, while JSD captures disagreement between rankers.
The results favor combining these signals under the evaluated configuration.

\begin{table}[H]
\caption{Answer-quality ablations of the uncertainty signal. 
All entries are percentages. Higher is better.}
\label{tab:uncertainty-ablation-quality}
\centering
\scriptsize
\setlength{\tabcolsep}{4.5pt}
\resizebox{\linewidth}{!}{%
\begin{tabular}{lcccccc}
\toprule
& \multicolumn{2}{c}{\textbf{CWQ}}
& \multicolumn{2}{c}{\textbf{WebQSP}}
& \multicolumn{2}{c}{\textbf{GrailQA}} \\
\cmidrule(lr){2-3}\cmidrule(lr){4-5}\cmidrule(lr){6-7}
\textbf{Variant}
& \textbf{Hits@1} & \textbf{F1}
& \textbf{Hits@1} & \textbf{F1}
& \textbf{Hits@1} & \textbf{F1} \\
\midrule
\textbf{\method}
& $\mathbf{80.42 \pm 0.29}$ & $\mathbf{70.96 \pm 0.52}$
& $\mathbf{86.69 \pm 0.45}$ & $\mathbf{77.16 \pm 0.27}$
& $\mathbf{85.43 \pm 0.13}$ & $\mathbf{79.02 \pm 0.19}$ \\
\midrule
Entropy-only Uncertainty
& $71.87 \pm 0.93$ & $62.18 \pm 1.12$
& $75.35 \pm 0.63$ & $\underline{64.25 \pm 0.54}$
& $70.49 \pm 0.61$ & $62.34 \pm 1.03$ \\
JSD-only Uncertainty
& $\underline{73.98 \pm 1.18}$ & $\underline{63.04 \pm 1.42}$
& $\underline{77.76 \pm 1.37}$ & $63.36 \pm 1.58$
& $\underline{71.97 \pm 1.29}$ & $\underline{64.86 \pm 1.76}$ \\
\bottomrule
\end{tabular}
}%
\end{table}

\begin{table}[H]
\caption{Efficiency ablations of the uncertainty signal.
Tokens are in thousands per question, and latency is in seconds per question.
Lower is better.}
\label{tab:uncertainty-ablation-efficiency}
\centering
\scriptsize
\setlength{\tabcolsep}{4.0pt}
\resizebox{\linewidth}{!}{%
\begin{tabular}{lcccccc}
\toprule
& \multicolumn{2}{c}{\textbf{CWQ}}
& \multicolumn{2}{c}{\textbf{WebQSP}}
& \multicolumn{2}{c}{\textbf{GrailQA}} \\
\cmidrule(lr){2-3}\cmidrule(lr){4-5}\cmidrule(lr){6-7}
\textbf{Variant}
& \textbf{Tokens} (k) & \textbf{Latency} (s)
& \textbf{Tokens} (k) & \textbf{Latency} (s)
& \textbf{Tokens} (k) & \textbf{Latency} (s) \\
\midrule
\textbf{\method}
& $\mathbf{12.14 \pm 0.33}$ & $\underline{37.19 \pm 1.46}$
& $\mathbf{6.75 \pm 0.01}$ & $\underline{21.61 \pm 1.38}$
& $\mathbf{6.41 \pm 0.07}$ & $\mathbf{24.69 \pm 1.87}$ \\
\midrule
Entropy-only Uncertainty
& $\underline{16.72 \pm 0.76}$ & $\mathbf{34.99 \pm 0.88}$
& $8.26 \pm 0.63$ & $\mathbf{19.67 \pm 1.47}$
& $\underline{6.92 \pm 0.09}$ & $\underline{30.64 \pm 2.59}$ \\
JSD-only Uncertainty
& $20.50 \pm 0.56$ & $38.64 \pm 2.47$
& $\underline{7.20 \pm 0.34}$ & $23.26 \pm 2.69$
& $7.26 \pm 0.62$ & $34.64 \pm 2.21$ \\
\bottomrule
\end{tabular}
}%
\end{table}

\subsection{Action Limit and Candidate Count Sensitivity}
\label{app:budget-sensitivity}

Tables~\ref{tab:max-actions-sensitivity} and~\ref{tab:top-k-sensitivity}
extend the one-factor analysis in Section~\ref{sec:hyperparameters} to the
action budget $T_{\max}$ and candidate number $K$. Each sweep changes only
the indicated parameter while retaining $\gamma_0=0.35$, $w_H=0.50$, and all
other default settings. 

\begin{table}[H]
\caption{Sensitivity to the action budget $T_{\max}$. Hits@1 and F1
are percentages. Token cost is in thousands of tokens per question, and latency
is in seconds per question. Higher is better for Hits@1 and F1, while lower is
better for tokens and latency. The default setting is shaded.}
\label{tab:max-actions-sensitivity}
\centering
\scriptsize
\setlength{\tabcolsep}{3.0pt}
\resizebox{\linewidth}{!}{%
\begin{tabular}{c*{12}{r}}
\toprule
& \multicolumn{4}{c}{\textbf{CWQ}}
& \multicolumn{4}{c}{\textbf{WebQSP}}
& \multicolumn{4}{c}{\textbf{GrailQA}} \\
\cmidrule(lr){2-5}\cmidrule(lr){6-9}\cmidrule(lr){10-13}
$T_{\max}$
& Hits@1 $\uparrow$ & F1 $\uparrow$ & Tokens $\downarrow$ & Latency $\downarrow$
& Hits@1 $\uparrow$ & F1 $\uparrow$ & Tokens $\downarrow$ & Latency $\downarrow$
& Hits@1 $\uparrow$ & F1 $\uparrow$ & Tokens $\downarrow$ & Latency $\downarrow$ \\
\midrule
10
& 78.94 & 68.11 & 9.365 & 31.272
& 84.62 & 74.31 & 4.266 & 17.634
& 79.25 & 72.46 & 4.834 & 18.714 \\
\rowcolor{blue!12}
15
& 80.42 & 70.96 & 12.140 & 37.194
& 86.69 & 77.16 & 6.751 & 21.610
& 85.43 & 79.02 & 6.414 & 24.690 \\
20
& 82.87 & 72.33 & 18.907 & 58.296
& 87.15 & 77.53 & 8.805 & 26.658
& 86.10 & 79.21 & 9.971 & 30.738 \\
\bottomrule
\end{tabular}%
}
\end{table}

Reducing the budget from 15 to 10 actions lowers token use and latency, but
also produces substantial Hits@1 and F1 degradation on all three datasets.
Increasing the budget from 15 to 20 yields only small Hits@1 gains and 
a little F1 improvement, while increasing both token cost and latency.
The default $T_{\max}=15$ therefore captures most of the available quality
gain without paying the full cost of the larger exploration budget.

\begin{table}[H]
\caption{Sensitivity to the candidate count $K$. Hits@1 and F1 are
percentages. Token cost is in thousands of tokens per question, and latency is in
seconds per question. Higher is better for Hits@1 and F1, while lower is
better for tokens and latency.}
\label{tab:top-k-sensitivity}
\centering
\scriptsize
\setlength{\tabcolsep}{3.0pt}
\resizebox{\linewidth}{!}{%
\begin{tabular}{c*{12}{r}}
\toprule
& \multicolumn{4}{c}{\textbf{CWQ}}
& \multicolumn{4}{c}{\textbf{WebQSP}}
& \multicolumn{4}{c}{\textbf{GrailQA}} \\
\cmidrule(lr){2-5}\cmidrule(lr){6-9}\cmidrule(lr){10-13}
$K$
& Hits@1 $\uparrow$ & F1 $\uparrow$ & Tokens $\downarrow$ & Latency $\downarrow$
& Hits@1 $\uparrow$ & F1 $\uparrow$ & Tokens $\downarrow$ & Latency $\downarrow$
& Hits@1 $\uparrow$ & F1 $\uparrow$ & Tokens $\downarrow$ & Latency $\downarrow$ \\
\midrule
5
& 79.83 & 70.80 & 10.605 & 29.419
& 85.36 & 75.47 & 5.324 & 19.781
& 82.06 & 75.86 & 6.169 & 27.861 \\
\rowcolor{blue!12}
10
& 80.42 & 70.96 & 12.140 & 37.194
& 86.69 & 77.16 & 6.751 & 21.610
& 85.43 & 79.02 & 6.414 & 24.690 \\
15
& 82.58 & 73.24 & 17.380 & 59.147
& 87.13 & 77.88 & 7.981 & 26.509
& 85.92 & 79.43 & 9.244 & 33.589 \\
\bottomrule
\end{tabular}%
}
\end{table}

Using only five relation candidates reduces token cost on all three datasets and
latency on CWQ and WebQSP, but consistently lowers answer quality. Expanding
the shortlist from $K=10$ to $K=15$ produces only modest Hits@1 and F1 gains
while increasing token cost and latency. GrailQA also shows that a smaller
candidate set need not reduce latency, because additional retries can
offset the cheaper per-step shortlist. Overall, $K=10$ provides the more
balanced operating point.

\section{Embedding Model Sensitivity}
\label{app:embedding-sensitivity}

The local LM relation ranker is an important source of inductive bias in
\method. We compare four checkpoints spanning compact English sentence
encoders and larger retrieval-oriented models: the six-layer
\texttt{multi-qa-MiniLM-L6-cos-v1}, based on MiniLM
\citep{wang2020minilm}, \texttt{all-mpnet-base-v2}, based on MPNet
\citep{song2020mpnet}, \texttt{bge-large-en-v1.5}, from the BGE model family
introduced with C-Pack \citep{xiao2024cpack}, and \texttt{bge-m3}, whose
training unifies dense, sparse, and multi-vector retrieval
\citep{chen2024bgem3}. Table~\ref{tab:embedding-models} summarizes the model
differences relevant to this study. Although BGE-M3 supports multiple retrieval
modes, \method uses its dense single-vector representation here so that the
router interface remains unchanged.

\begin{table}[H]
\caption{Embedding models used in the sensitivity study. Parameter counts
and maximum lengths characterize the underlying models. Only dense
single-vector retrieval is used in these experiments.}
\label{tab:embedding-models}
\centering
\scriptsize
\setlength{\tabcolsep}{4.0pt}
\begin{tabular}{llllrrl}
\toprule
\textbf{Model Name} & \textbf{Checkpoint} & \textbf{Backbone} & \textbf{Layers} & \textbf{Params.} & \textbf{Dim.} & \textbf{Max. length} \\
\midrule
MiniLM & \texttt{multi-qa-MiniLM-L6-cos-v1} & MiniLM/BERT & 6 & 22.7M & 384 & 512 \\
MPNet & \texttt{all-mpnet-base-v2} & MPNet-base & 12 & 109M & 768 & 384 \\
BGE-large & \texttt{bge-large-en-v1.5} & BERT-large & 24 & 335M & 1,024 & 512 \\
BGE-M3 & \texttt{bge-m3} & XLM-RoBERTa & 24 & 568M & 1,024 & 8,192 \\
\bottomrule
\end{tabular}
\end{table}

\subsection{Evaluation Protocol}

We ran the embedding study independently of the main evaluation in
Table~\ref{tab:main-results}. This includes the BGE-M3 runs reported in
Table~\ref{tab:embedding-answer-quality}. We randomly sampled 400 questions
from each of CWQ test, WebQSP test, and GrailQA dev and held each subset
fixed across all checkpoints and runs in this study.
The sampled CWQ questions comprise 50 comparative, 150 composition, 150
conjunction, and 50 superlative questions. The GrailQA subset contains 94 i.i.d., 85
compositional, and 221 zero-shot questions. Each dataset--checkpoint pair uses
\texttt{gpt-5.6-luna} for three runs with temperature 0, uncertainty threshold
0.35, entropy weight 0.5,
candidate top-$K=10$, maximum 15 actions, and two default retries.

\subsection{Answer quality}

Table~\ref{tab:embedding-answer-quality} compares Hits@1 and macro F1
across the four embedding models. Entries give the mean and standard
deviation over three runs. Within each dataset, \textbf{bold} and
\underline{underlining} indicate the best and second-best means.

BGE-M3 ranks first and BGE-large second on both metrics across
all three datasets. Relative to MiniLM, BGE-M3 improves macro F1 by 11.86
points on CWQ, 14.41 on WebQSP, and 8.90 on GrailQA.

\begin{table}[H]
\caption{Answer quality (\%) by embedding model.}
\label{tab:embedding-answer-quality}
\centering
\small
\setlength{\tabcolsep}{7.0pt}
\begin{tabular}{llrr}
\toprule
\textbf{Dataset} & \textbf{Embedding} & \textbf{Hits@1} & \textbf{Macro F1} \\
\midrule
\multirow{4}{*}{\shortstack[l]{CWQ test\\(400)}}
& MiniLM & $64.58 \pm 0.14$ & $60.45 \pm 0.73$ \\
& MPNet & $69.58 \pm 1.18$ & $63.54 \pm 0.43$ \\
& BGE-large & \underline{$79.58 \pm 0.95$} & $\underline{69.40 \pm 1.11}$ \\
& BGE-M3 & $\mathbf{81.33 \pm 0.38}$ & $\mathbf{72.31 \pm 0.63}$ \\
\midrule
\multirow{4}{*}{\shortstack[l]{WebQSP test\\(400)}}
& MiniLM & $68.92 \pm 1.38$ & $60.57 \pm 0.99$ \\
& MPNet & $71.75 \pm 0.50$ & $62.92 \pm 0.23$ \\
& BGE-large & \underline{$81.75 \pm 0.43$} & \underline{$70.21 \pm 0.75$} \\
& BGE-M3 & $\mathbf{85.25 \pm 0.43}$ & $\mathbf{74.98 \pm 0.73}$ \\
\midrule
\multirow{4}{*}{\shortstack[l]{GrailQA dev\\(400)}}
& MiniLM & $72.92 \pm 1.13$ & $70.61 \pm 0.76$ \\
& MPNet & $73.92 \pm 0.76$ & $71.31 \pm 0.51$ \\
& BGE-large & \underline{$77.67 \pm 0.80$} & \underline{$74.07 \pm 0.74$} \\
& BGE-M3 & $\mathbf{86.17 \pm 0.95}$ & $\mathbf{79.51 \pm 0.36}$ \\
\bottomrule
\end{tabular}
\end{table}

\subsection{Retrieval Quality}

Entries give three-run means $\pm$ standard deviations. \textbf{Bold} and
\underline{underlining} mark the best and second-best means per dataset.

BGE-M3 has the highest strict H@1 and MRR@10 on all three datasets
(Table~\ref{tab:embedding-strict-retrieval}). On GrailQA, strict H@1 rises
from 49.97\% for MiniLM to 56.22\% for BGE-large. The size of the gap
between checkpoints also depends on how we score relation direction.
On CWQ, for example, the H@1 gap between BGE-M3 and BGE-large widens
when we count inverse predicates traversed in the opposite direction
(Table~\ref{tab:embedding-inverse-retrieval}).

\begin{table}[H]
\caption{Strict gold-edge retrieval quality.
H@$k$ and MRR@10 are reported as percentages.}
\label{tab:embedding-strict-retrieval}
\centering
\scriptsize
\setlength{\tabcolsep}{5.0pt}
\begin{tabular}{llrrrr}
\toprule
\textbf{Dataset} & \textbf{Embedding} & \textbf{H@1} & \textbf{H@5} & \textbf{H@10} & \textbf{MRR@10 (\%)} \\
\midrule
\multirow{4}{*}{\shortstack[l]{CWQ test\\(400)}}
& MiniLM & $44.30 \pm 0.13$ & $50.53 \pm 0.24$ & $51.41 \pm 0.23$ & $46.98 \pm 0.17$ \\
& MPNet & $44.24 \pm 0.83$ & $49.50 \pm 0.95$ & $51.90 \pm 0.65$ & $46.66 \pm 0.69$ \\
& BGE-large & \underline{$45.40 \pm 0.63$} & \underline{$51.54 \pm 0.78$} & \underline{$52.29 \pm 0.85$} & \underline{$48.09 \pm 0.56$} \\
& BGE-M3 & $\mathbf{48.38 \pm 0.28}$ & $\mathbf{54.23 \pm 0.14}$ & $\mathbf{54.72 \pm 0.15}$ & $\mathbf{50.67 \pm 0.19}$ \\
\midrule
\multirow{4}{*}{\shortstack[l]{WebQSP test\\(400)}}
& MiniLM & $65.63 \pm 0.99$ & $89.33 \pm 0.59$ & \underline{$91.50 \pm 0.70$} & $75.66 \pm 0.75$ \\
& MPNet & $67.38 \pm 0.75$ & $88.21 \pm 0.89$ & $90.21 \pm 0.51$ & $76.21 \pm 0.46$ \\
& BGE-large & \underline{$71.75 \pm 1.23$} & \underline{$89.50 \pm 0.65$} & $91.29 \pm 0.47$ & \underline{$79.41 \pm 0.90$} \\
& BGE-M3 & $\mathbf{75.08 \pm 0.64}$ & $\mathbf{90.33 \pm 0.26}$ & $\mathbf{93.13 \pm 0.25}$ & $\mathbf{81.24 \pm 0.30}$ \\
\midrule
\multirow{4}{*}{\shortstack[l]{GrailQA dev\\(400)}}
& MiniLM & $49.97 \pm 0.18$ & $52.96 \pm 0.10$ & $56.26 \pm 0.18$ & $51.37 \pm 0.12$ \\
& MPNet & $41.15 \pm 0.22$ & $48.74 \pm 0.13$ & $58.84 \pm 0.26$ & $46.43 \pm 0.19$ \\
& BGE-large & \underline{$56.22 \pm 0.10$} & \underline{$58.93 \pm 0.05$} & \underline{$63.10 \pm 0.10$} & \underline{$58.16 \pm 0.28$} \\
& BGE-M3 & $\mathbf{57.53 \pm 0.14}$ & $\mathbf{62.18 \pm 0.19}$ & $\mathbf{69.06 \pm 0.13}$ & $\mathbf{60.77 \pm 0.14}$ \\
\bottomrule
\end{tabular}
\end{table}

\begin{table}[H]
\caption{Inverse-aware gold-edge retrieval quality on the 400-question
subsets. H@$k$ and MRR@10 are reported as percentages.}
\label{tab:embedding-inverse-retrieval}
\centering
\scriptsize
\setlength{\tabcolsep}{5.0pt}
\begin{tabular}{llrrrr}
\toprule
\textbf{Dataset} & \textbf{Embedding} & \textbf{H@1} & \textbf{H@5} & \textbf{H@10} & \textbf{MRR@10 (\%)} \\
\midrule
\multirow{4}{*}{\shortstack[l]{CWQ test\\(400)}}
& MiniLM & $64.49 \pm 0.72$ & $73.80 \pm 0.58$ & $75.12 \pm 0.54$ & $68.58 \pm 0.54$ \\
& MPNet & $63.71 \pm 0.72$ & $72.54 \pm 1.04$ & $75.68 \pm 0.57$ & $67.72 \pm 0.66$ \\
& BGE-large & \underline{$69.89 \pm 1.25$} & \underline{$77.23 \pm 1.10$} & \underline{$83.41 \pm 1.06$} & \underline{$73.95 \pm 0.97$} \\
& BGE-M3 & $\mathbf{76.74 \pm 0.83}$ & $\mathbf{82.95 \pm 0.38}$ & $\mathbf{88.85 \pm 0.21}$ & $\mathbf{79.96 \pm 0.37}$ \\
\midrule
\multirow{4}{*}{\shortstack[l]{WebQSP test\\(400)}}
& MiniLM & $74.25 \pm 0.45$ & $90.04 \pm 0.69$ & \underline{$93.50 \pm 0.70$} & $78.34 \pm 1.33$ \\
& MPNet & $75.71 \pm 0.81$ & $90.21 \pm 0.72$ & $92.58 \pm 0.69$ & $79.96 \pm 0.28$ \\
& BGE-large & \underline{$77.33 \pm 0.95$} & \underline{$91.71 \pm 0.83$} & $93.29 \pm 0.58$ & \underline{$81.26 \pm 1.70$} \\
& BGE-M3 & $\mathbf{80.67 \pm 0.72}$ & $\mathbf{92.50 \pm 0.38}$ & $\mathbf{95.62 \pm 0.45}$ & $\mathbf{83.72 \pm 0.65}$ \\
\midrule
\multirow{4}{*}{\shortstack[l]{GrailQA dev\\(400)}}
& MiniLM & $67.13 \pm 0.53$ & $75.63 \pm 0.22$ & $80.24 \pm 0.10$ & $71.46 \pm 0.39$ \\
& MPNet & $69.56 \pm 0.81$ & $77.38 \pm 0.88$ & $83.46 \pm 0.91$ & $74.18 \pm 0.82$ \\
& BGE-large & \underline{$74.99 \pm 0.11$} & \underline{$78.66 \pm 0.10$} & \underline{$88.95 \pm 0.17$} & \underline{$77.39 \pm 0.08$} \\
& BGE-M3 & $\mathbf{79.85 \pm 0.57}$ & $\mathbf{87.97 \pm 0.67}$ & $\mathbf{92.26 \pm 0.53}$ & $\mathbf{82.97 \pm 0.46}$ \\
\bottomrule
\end{tabular}
\end{table}

\subsection{Efficiency and Interpretation}

Results are reported as mean $\pm$ standard deviation over three runs.
Within each dataset, the best and second-best means are shown in
\textbf{bold} and \underline{underlined}, respectively.

Table~\ref{tab:embedding-efficiency} shows that model size does not induce a
monotonic end-to-end cost increase. LLM calls vary only modestly, and BGE-M3 is
faster than the compact checkpoints on WebQSP but slower than BGE-large on
GrailQA. These latency measurements include LLM inference, graph queries, routing, retries,
and embedding computation. They are not isolated encoder benchmarks. Input
and output are thousands of tokens per question. Cached tokens are included in
the input counts rather than added to them.

Taken together, the results suggest that stronger relation representations can
improve both gold-edge ranking and final answers. BGE-M3 is the strongest
LM ranker backbone in the sensitivity test, followed by BGE-large.

\begin{table}[H]
\caption{LLM usage and end-to-end latency per question.
Input and output are thousands of tokens. Lower is better.}
\label{tab:embedding-efficiency}
\centering
\scriptsize
\setlength{\tabcolsep}{4.0pt}
\begin{tabular}{llrrrr}
\toprule
\textbf{Dataset} & \textbf{Embedding} & \textbf{LLM calls} & \textbf{Input} & \textbf{Output} & \textbf{Latency (s)} \\
\midrule
\multirow{4}{*}{\shortstack[l]{CWQ test\\(400)}}
& MiniLM & $6.578 \pm 0.022$ & $\mathbf{12.836 \pm 0.050}$ & $\mathbf{1.308 \pm 0.008}$ & $54.552 \pm 0.515$ \\
& MPNet & \underline{$6.409 \pm 0.050$} & \underline{$14.000 \pm 0.059$} & $1.645 \pm 0.030$ & $\mathbf{48.727 \pm 0.809}$ \\
& BGE-large & $6.446 \pm 0.006$ & $16.068 \pm 0.050$ & $1.481 \pm 0.026$ & $50.089 \pm 0.464$ \\
& BGE-M3 & $\mathbf{6.260 \pm 0.091}$ & $15.646 \pm 1.081$ & \underline{$1.428 \pm 0.095$} & \underline{$49.197 \pm 1.758$} \\
\midrule
\multirow{4}{*}{\shortstack[l]{WebQSP test\\(400)}}
& MiniLM & \underline{$2.739 \pm 0.035$} & $\mathbf{5.863 \pm 0.024}$ & $0.740 \pm 0.098$ & $24.377 \pm 0.150$ \\
& MPNet & $2.753 \pm 0.016$ & \underline{$5.976 \pm 0.018$} & $0.744 \pm 0.036$ & \underline{$22.631 \pm 0.433$} \\
& BGE-large & $\mathbf{2.704 \pm 0.029}$ & $6.060 \pm 0.061$ & \underline{$0.736 \pm 0.029$} & $23.057 \pm 0.157$ \\
& BGE-M3 & $2.856 \pm 0.029$ & $6.206 \pm 0.021$ & $\mathbf{0.653 \pm 0.18}$ & $\mathbf{21.135 \pm 0.023}$ \\
\midrule
\multirow{4}{*}{\shortstack[l]{GrailQA dev\\(400)}}
& MiniLM & \underline{$2.382 \pm 0.024$} & $5.543 \pm 0.025$ & \underline{$0.605 \pm 0.008$} & \underline{$18.285 \pm 0.371$} \\
& MPNet & $2.465 \pm 0.043$ & $\mathbf{4.721 \pm 0.083}$ & $\mathbf{0.527 \pm 0.039}$ & $28.712 \pm 1.165$ \\
& BGE-large & $\mathbf{2.372 \pm 0.048}$ & $5.558 \pm 0.030$ & $0.608 \pm 0.005$ & $\mathbf{17.622 \pm 0.126}$ \\
& BGE-M3 & $2.638 \pm 0.009$ & \underline{$4.903 \pm 0.039$} & $0.673 \pm 0.003$ & $23.245 \pm 0.347$ \\
\bottomrule
\end{tabular}
\end{table}

\input{sections/case_studies}

\section{Limitations and Scope}
\label{app:limitations}
The method is evaluated under a deliberately bounded setting. First, the
entity and relation semantics, topic links, and executable graph operations
depend on Freebase and on the fixed KG snapshot used in this work. Changes in
the underlying schema, aliases, or snapshot contents may change
both the available candidate relations and the final answers. The reported
results should not be interpreted as snapshot-independent KGQA performance.

Second, the Query Planner and LLM relation ranker rely on an external LLM API.
Consequently, API model revisions, service availability, latency, rate limits,
and nondeterministic output behavior are part of the operational environment.
The local LM ranker removes a local embedding-service dependency, but it does
not make the planner/ranker stack fully self-contained. Exact reproduction
requires recording the external model/version and API configuration in
addition to the local code and checkpoint state.

Third, the empirical study covers only three datasets: CWQ, WebQSP, and
GrailQA. Several diagnostic, embedding, and sensitivity analyses use a finite
question subset rather than the complete public split, and the repeated-run
protocol uses only three seeds, $\{1,2,3\}$. These choices support controlled
comparisons but do not establish robustness across all question distributions,
larger seed ensembles, other knowledge graphs, or alternative LLM providers.
The scope of the claims is therefore limited to the stated Freebase snapshot,
the evaluated datasets and subsets, and the reported three-seed protocol.

%% file: sections/case_studies.tex
\section{Case Study and Mechanism Analysis}
\label{app:case-studies}

\newcommand{\casecostline}[3][]{%
\mbox{\makebox[3.4em][r]{$#2$}${}\pm{}$%
\makebox[3.4em][r]{$#3$}\makebox[0.45em][l]{$#1$}}%
}
\newcommand{\casecosts}[5][]{%
\casecostline{#2\phantom{0}}{#3\phantom{0}}\par
\casecostline[#1]{#4}{#5}%
}

These two cases illustrate adaptive relation exploration and memory-to-action loop 
using recorded traces. Costs report mean $\pm$ sample standard deviation 
over all three runs, including unsuccessful ones. 
The displayed Hit count uses the overlap/any-gold-hit definition, with answer sets evaluated per run. 
All methods use \texttt{gpt-5.6-luna} as the LLM backbone.

\subsection{Adaptive Exploration: Allocating Exploration Budget}
\label{app:case-adaptive-exploration}

\begin{table}[H]
\caption{CWQ case: \method and three methods' exploration paths. 
         Each method select paths from the best performance from three runs.}
\label{tab:case-adaptive-exploration}
\centering
\footnotesize
\setlength{\tabcolsep}{4pt}
\renewcommand{\arraystretch}{1.15}
\begin{tabular}{>{\raggedright\arraybackslash}p{\dimexpr0.42\linewidth-2\tabcolsep\relax}
*{4}{>{\raggedleft\arraybackslash}p{\dimexpr0.10\linewidth-2\tabcolsep\relax}}
>{\raggedright\arraybackslash}p{\dimexpr0.18\linewidth-2\tabcolsep\relax}}
\toprule
\multicolumn{6}{p{\dimexpr\linewidth-2\tabcolsep\relax}}{\textbf{Question.} What college with the
latest founding date did Theodore Schwann attend?} \\
\multicolumn{6}{p{\dimexpr\linewidth-2\tabcolsep\relax}}{\textbf{CWQ ID.}
{\scriptsize\texttt{WebQTest-1732\_2cab9ad36ae89d0762bb7b30e74a7e32}}} \\
\multicolumn{6}{p{\dimexpr\linewidth-2\tabcolsep\relax}}{\textbf{Gold answer.} University of Bonn
(\texttt{m.0m7yh}).} \\
\midrule
\textbf{Decision / selected relation}
& $H$ & $J$ & $\rho$ & $\gamma$ & \textbf{Route} \\
\midrule
\rowcolor{blue!5}
1. Retrieve education records\newline
{\scriptsize\texttt{people.person.education}}
& 0.000 & 0.542 & 0.135 & 0.312 & \policyone \\
\rowcolor{blue!5}
2. Resolve attended institutions\newline
{\scriptsize\texttt{education.education.institution}}
& 0.000 & 0.516 & 0.129 & 0.327 & \policyone \\
\rowcolor{orange!10}
3. Retrieve founding dates\newline
{\scriptsize\texttt{organization.organization.date\_founded}}
& 0.301 & 0.537 & 0.360 & 0.312 & \policytwo \\
\bottomrule
\end{tabular}
\par\smallskip
\begin{tabular}{>{\raggedright\arraybackslash}p{\dimexpr0.10\linewidth-2\tabcolsep\relax}
>{\raggedright\arraybackslash}p{\dimexpr0.51\linewidth-2\tabcolsep\relax}
>{\raggedright\arraybackslash}p{\dimexpr0.175\linewidth-2\tabcolsep\relax}
>{\raggedleft\arraybackslash\microtypesetup{protrusion=false}}p{\dimexpr0.215\linewidth-2\tabcolsep\relax}}
\toprule
\textbf{Method} & \textbf{Recorded reasoning path}
& \textbf{Output / Hits@1 (Count)} & \mbox{\textbf{Latency (s)}}\par\mbox{\textbf{Tokens (k)}} \\
\midrule
\rowcolor{blue!5}
\method
& Schwann $\to$ education records $\to$ attended institutions $\to$
founding dates $\to$ latest institution. Policies are 
\policyone $\to$ \policyone $\to$ \policytwo, as logged above.
& University of Bonn\newline
\texttt{m.0m7yh}\newline Hits@1 (Count): 3/3
& \casecosts{34.10}{2.65}{5.534}{0.054} \\
\midrule
SoG
& Retrieve three education records, and resolve all three institution IDs.
List their properties and query \texttt{date\_founded} for each institution.
Finally return Bonn (11 \texttt{Search} calls).
& University of Bonn\newline
\texttt{m.0m7yh}\newline Hits@1 (Count): 3/3
& \casecosts{31.78}{3.27}{10.204}{0.016} \\
\midrule
PoG
& \texttt{people.person.education} $\to$ three CVT IDs. Stop at depth 1:
memory lacks institutions and dates, yet the evaluator labels a CVT ID
``University of Bonn.'' No institution or founding-date traversal is logged.
& Label: Bonn\newline
\texttt{m.0n0tzlj}\newline
(education record)\newline Hits@1 (Count): 0/3
& \casecosts{51.20}{1.40}{4.372}{0.119} \\
\midrule
VoG
& Follow \texttt{people.person.education}, and query
\texttt{education.education.start\_date} on two records (1829, 1830).
The verifier flags attendance, not founding dates. Two plan revisions fail
to recover institution or founding-date evidence, and stop at depth 2.
& No answer ($\varnothing$)\newline
Insufficient evidence\newline Hits@1 (Count): 0/3
& \casecosts{151.81}{45.98}{15.082}{11.680} \\
\bottomrule
\end{tabular}
\par\smallskip
\begin{minipage}{\linewidth}
\textit{Note.} This case uses $w_H=0.75$ rather than the default $0.50$, so
$\rho=0.75H+0.25J$. The reported $H$, $J$, and $\rho$ are rounded independently
to three decimal places.
\end{minipage}
\end{table}

\textbf{Analysis.}
Exploration budget is allocated unevenly across the reasoning path.
\method probes one relation at each of the first two decisions through
\policyone. When founding dates and visiting scholars receive tied LLM
scores, the uncertainty exceeds the threshold and \policytwo probes 
five shortlisted relations. Additional exploration is thus concentrated 
on the ambiguous decision that determines the date comparison. 
SoG also succeeds through 11 Search calls, spending its budget on explicit 
property inspection across three institutions. PoG stops before resolving 
institutions or retrieving founding dates, leaving the required comparison 
unsupported. VoG spends two plan revisions on a trajectory that retrieves 
attendance dates, but never obtains the missing founding dates. The distinction 
is not simply a larger budget. It is whether additional exploration is 
triggered at the right decision and produces the evidence needed to answer.

\clearpage
\subsection{Contextual Retry after a Failed Branch}
\label{app:case-memory-to-action}

\begin{table}[H]
\caption{
    GrailQA case: \method and three methods' exploration paths. 
    Each method select paths from the best performance from three runs.}
\label{tab:case-memory-to-action}
\centering
\footnotesize
\setlength{\tabcolsep}{4pt}
\renewcommand{\arraystretch}{1.10}
\begin{tabular}{>{\raggedright\arraybackslash}p{\dimexpr0.09\linewidth-2\tabcolsep\relax}
>{\raggedright\arraybackslash}p{\dimexpr0.18\linewidth-2\tabcolsep\relax}
>{\raggedright\arraybackslash}p{\dimexpr0.43\linewidth-2\tabcolsep\relax}
>{\raggedright\arraybackslash}p{\dimexpr0.30\linewidth-2\tabcolsep\relax}}
\toprule
\multicolumn{4}{p{\dimexpr\linewidth-2\tabcolsep\relax}}{\textbf{Question.}
A variant of ATmega168PA is in what computer processor family?} \\
\multicolumn{4}{p{\dimexpr\linewidth-2\tabcolsep\relax}}{\textbf{GrailQA ID.}
\texttt{3204168005000} (compositional).} \\
\multicolumn{4}{p{\dimexpr\linewidth-2\tabcolsep\relax}}{\textbf{Gold answer.}
Atmel AVR (\texttt{m.0pk4w}).} \\
\multicolumn{4}{p{\dimexpr\linewidth-2\tabcolsep\relax}}{\textbf{Subgoals.}
\texttt{c1s1}: identify the variant. \texttt{c1s2}: identify its processor family.} \\
\midrule
\textbf{Step} & \textbf{Attempt / subgoal}
& \textbf{Recorded action and path} & \textbf{Result / control effect} \\
\midrule
1 & Attempt 1\newline \texttt{c1s1}
& ATmega168PA $\to$ megaAVR.\newline
Outgoing \texttt{processor\_family}.
& Subgoal unfinished.\newline
\texttt{expected\_output\_type} triggers the memory update. \\
\midrule
\rowcolor{orange!10}
2 & Attempt 2\newline \texttt{c1s1}
& Resume at ATmega168PA. Exclude the outgoing
\texttt{processor\_family} action at this source and subgoal.
& No outgoing candidate remains. Switch to incoming relations. \\
\midrule
\rowcolor{blue!5}
3 & Attempt 2\newline \texttt{c1s1}
& ATmega168PA $\leftarrow$ megaAVR.\newline
Incoming \texttt{variants} via \texttt{get\_head\_entity}.
& Complete \texttt{c1s1}. Pass megaAVR to \texttt{c1s2}. \\
\midrule
\rowcolor{blue!5}
4 & Attempt 2\newline \texttt{c1s2}
& megaAVR $\to$ Atmel AVR.\newline
Outgoing \texttt{processor\_family} remains usable at the new source.
& Complete \texttt{c1s2}. Return \texttt{m.0pk4w}. \\
\bottomrule
\end{tabular}
\par\smallskip
\begin{tabular}{>{\raggedright\arraybackslash}p{\dimexpr0.16\linewidth-2\tabcolsep\relax}
>{\raggedright\arraybackslash}p{\dimexpr0.45\linewidth-2\tabcolsep\relax}
>{\raggedright\arraybackslash}p{\dimexpr0.175\linewidth-2\tabcolsep\relax}
>{\raggedleft\arraybackslash\microtypesetup{protrusion=false}}p{\dimexpr0.215\linewidth-2\tabcolsep\relax}}
\toprule
\textbf{Method} & \textbf{Recorded reasoning and stopping behavior}
& \textbf{Output / Hits@1 (Count)} & \mbox{\textbf{Latency (s)}}\par\mbox{\textbf{Tokens (k)}} \\
\midrule
\rowcolor{blue!5}
\method
& \textbf{Contextual action exclusion.} Run 2 blocks the failed action,
switches direction, and reuses \texttt{processor\_family} at megaAVR.
& Atmel AVR\newline \texttt{m.0pk4w}\newline Hits@1 (Count): 3/3
& \casecosts{20.43}{1.97}{4.633}{0.350} \\
\midrule
SoG
& \textbf{Tool-response history.} One outgoing \texttt{Search} at
ATmega168PA retrieves megaAVR. The agent stops at this intermediate entity
in all three runs, without the required second hop.
& megaAVR\newline \texttt{m.06qhzs3}\newline Hits@1 (Count): 0/3
& \casecosts{18.64}{1.35}{2.239}{0.113} \\
\midrule
DoG
& \textbf{Debate-capable design, but no debate invoked.} The first answer trial
accepts the direct \texttt{processor\_family} triple and returns megaAVR in
all three runs, before any rewriting or correction.
& megaAVR\newline \texttt{m.06qhzs3}\newline Hits@1 (Count): 0/3
& \casecosts{23.31}{0.79}{0.781}{0.007} \\
\midrule
VoG
& \textbf{Verification and revision.} Run 2 reaches megaAVR, then follows
the inverse \texttt{processor\_family} edge back to ATmega168PA.
Two revisions still yield megaAVR. Run 3 instead follows the outgoing
edge to Atmel AVR and succeeds.
& megaAVR\newline \texttt{m.06qhzs3}\newline Hits@1 (Count): 1/3
& \casecosts{81.42}{4.55}{6.375}{2.017} \\
\bottomrule
\end{tabular}
\end{table}

\textbf{Analysis.}
\method uses the failed branch to constrain
its next action. It excludes \texttt{processor\_family} at ATmega168PA 
in \texttt{c1s1} as the first subgoal is to find the \texttt{variants} type, 
and reuses \texttt{processor\_family} in \texttt{c1s2} at megaAVR to reach the 
correct answer Atmel AVR.
The exclusion is specific to the source and subgoal, preserving a useful
relation elsewhere. SoG treats the first retrieved family as the final
answer and misses the remaining compositional step. DoG makes the same
premature sufficiency judgment, so debate and rewriting are never triggered.
VoG runs 1 and 2 revisit ATmega168PA and return megaAVR despite verification
and revision. Its third run follows the outgoing edge and succeeds.
These traces show that detecting an inconsistency does not guarantee a
corrective graph action. The case illustrates retry-scoped exact traversal
exclusion during retry.